\documentclass[letterpaper, 10 pt, conference]{ieeeconf}  % Comment this line out if you need a4paper

\usepackage{amsmath,amsfonts}
\usepackage{algorithmic}
\usepackage{array}
\usepackage{subcaption}
\usepackage{textcomp}
\usepackage{textgreek}
\usepackage{stfloats}
\usepackage{pifont}
\usepackage{cite}
\makeatletter
\let\NAT@parse\undefined
\makeatother
\usepackage{lineno,hyperref}
\usepackage{amsmath,booktabs,tabularx,makecell}
\usepackage{multirow}
\usepackage{booktabs} 
\hypersetup{
	colorlinks=true, % ??????????????
	linkcolor=blue,  % ???????
	citecolor=blue, % ???????
	urlcolor=red     % URL ?????
}
\usepackage{url}
\usepackage{verbatim}
\usepackage{graphicx}
\usepackage{xcolor}
\def\BibTeX{{\rm B\kern-.05em{\sc i\kern-.025em b}\kern-.08em
		T\kern-.1667em\lower.7ex\hbox{E}\kern-.125emX}}
\usepackage{balance}
\title{\LARGE \bf
Real-Time Residual-Stabilized Cartesian Backbone Dynamics for Planar Tendon-Driven Continuum Robots}

\author{Ke Wu$^{}$, Fangju Yang$^{}$, Xiaohui Zhang$^{}$, Junda He$^{}$, Guanjun Bao$^{}$, Jingang Yi$^{}$, Jian S. Dai$^{}$% <-this % stops a space
}

\begin{document}

\maketitle
\thispagestyle{empty}
\pagestyle{empty}

%%%%%%%%%%%%%%%%%%%%%%%%%%%%%%%%%%%%%%%%%%%%%%%%%%%%%%%%%%%%%%%%%%%%%%%%%%%%%%%%
\begin{abstract}
Task-space feedback and state estimation for tendon-driven continuum robots motivate dynamic models that directly predict Cartesian backbone geometry. We formulate the dynamics of a planar tendon-driven continuum robot using only the two Cartesian components of backbone position as configuration fields. This formulation reduces the conventional position–rotation model’s two planar force balances and out-of-plane moment balance exactly to two coupled partial differential equations, making the full Cartesian backbone shape a direct output. The model supports force and displacement actuation without explicitly solving for distributed tendon–backbone interaction forces. It accounts for axial compression, bending, rotary inertia, distributed external loads, and spatial variations in mechanical properties, geometry, and tendon routing. After spatial reduction, we prescribe residual decay dynamics and differentiate the residuals analytically in time, yielding an explicit, residual-stabilized scheme with a closed-form jerk expression evaluated by a single linear solve per update. The predicted backbone shapes agree with the geometric
variable strain (GVS) reference. At a time step
of \(50\,\mu\mathrm{s}\), the scheme keeps the dynamics residual
bounded in all four simulations, while explicit Euler shows sharp
residual growth in three. Updates average \(0.0984\,\mathrm{ms}\),
about one-twelfth the GVS update time. Across four hardware trials,
the normalized mean backbone-position error peaks at \(4.9\%\)
during the rapid step response and stays below \(2.4\%\) in the
other three trials. These results support direct Cartesian shape
prediction for task-space estimation and control.

\end{abstract}

% \begin{IEEEkeywords}
% Tendon-driven continuum robots, Cartesian dynamics, real-time modeling, residual stabilization
% \end{IEEEkeywords}

%%%%%%%%%%%%%%%%%%%%%%%%%%%%%%%%%%%%%%%%%%%%%%%%%%%%%%%%%%%%%%%%%%%%%%%%%%%%%%%%

\section{Introduction}

Tendon-driven continuum robots can navigate confined spaces and adapt
to their surroundings by deforming along their backbones~\cite{russo2023continuum}.
Accurate motion prediction for these robots calls for physics-based
dynamic models that capture their nonlinear, distributed mechanics~\cite{armanini2023soft}.
Such models support state estimation~\cite{zheng2024full},
feedback control~\cite{della2023model}, and simulation-based
learning~\cite{naughton2021elastica}. For online applications, they
must also be efficient enough to propagate the state at the required
rate~\cite{till2019real}. In task-space control, for example, tracking
a Cartesian tip trajectory may require avoiding collisions along the
entire backbone~\cite{hachen2025nonlinear}. Similarly, model-based shape
estimation can combine optically measured backbone positions with
model predictions at the corresponding locations~\cite{ferguson2024unified}.
The choice of configuration representation therefore determines how
directly a dynamic model can provide the Cartesian quantities needed
for feedback and estimation.

Using the cross-sectional angle as the sole configuration field gives
a compact description of planar bending~\cite{yang2026lightweightC}.
Piecewise constant-curvature (PCC) models approximate the backbone
with circular arcs, yielding a finite-dimensional description for
dynamic control~\cite{katzschmann2019dynamic}. When loading causes
curvature to vary within a segment, resolving that variation may
require finer subdivision and more configuration variables
~\cite{rao2021model}. Strain-based Cosserat models describe distributed
deformation using the local strains that enter the constitutive laws
~\cite{boyer2020dynamics}. These formulations require kinematic
reconstruction of backbone positions before comparison with Cartesian
task references or measurements. Cartesian formulations provide
these positions directly. Gravagne et al.~\cite{gravagne2003large}
retain backbone position and cross-sectional orientation as
independent fields to account for shear. Sadati et al.
~\cite{sadati2019reduced} use absolute nodal positions and orientations,
so the configuration dimension grows with spatial refinement.
Luo et al.~\cite{luo2020spline} represent the continuous centerline
with a finite set of spline control points, linking geometric
resolution to the size of the reduced model. Wu et al.~\cite{wu2026cartesiankinetostatics} use two Cartesian
backbone-position fields to trace planar equilibrium configurations
under varying tendon inputs. The formulation gives the equilibrium
shape directly, leaving the inertial response to rapid tendon
actuation outside its scope.

The equations governing this inertial response depend on how tendon
actuation is prescribed. For prescribed tensions, Rucker and Webster
explicitly model the terminal and distributed loads on the backbone
for general tendon routing~\cite{rucker2011statics}. For prescribed
displacements, tendon tensions follow from the coupled tendon--backbone
mechanics~\cite{oliver2019continuum}. Enforcing prescribed lengths as
equality constraints for taut, inextensible tendons makes their tensions
algebraic unknowns and yields a differential--algebraic
system~\cite{gilbert2021mathematical}. Yang et al. derive a variational dynamic model for both input modes without explicitly computing distributed tendon--backbone interaction forces ~\cite{yang2026lightweightC}. Their
displacement-driven model, however, assumes an inextensible backbone
and equal and opposite tendon displacements, excluding axial compression
from simultaneous shortening of both tendons.

For online prediction, the numerical solver must advance the state
efficiently while maintaining consistency with the equations of motion
and actuation constraints. Till et al.~\cite{till2019real} combine
implicit time discretization with iterative shooting, which requires
repeated spatial integration within each time step. Strain
parameterization yields finite-dimensional dynamics for time
integration~\cite{boyer2020dynamics}. Mathew
et al.~\cite{mathew2026analytical} use analytical state Jacobians to
accelerate implicit integration of the strain-based dynamics, while
each implicit step still requires a nonlinear solve. Yang
et al.~\cite{yang2026lightweightC} use Galerkin reduction and solve
a linear system for the modal accelerations in each explicit update.
Their scheme, however, prescribes no decay dynamics to correct
residual drift during time stepping.

To predict the inertial response of the entire backbone to rapid tendon
actuation directly in task space, we formulate the planar dynamics in
two Cartesian position fields under prescribed tendon tensions or
independently prescribed tendon displacements and derive a
residual-stabilized explicit scheme for efficient time integration.
The main contributions are as follows.

\begin{enumerate}
\item \textbf{Task-aligned reduced-field Cartesian dynamics.}
We reduce the two planar force balances
and the moment balance exactly to two coupled PDEs in the Cartesian
components of backbone position. The equations retain translational
and rotary inertia and give the full backbone shape directly. The
same formulation accepts either prescribed tendon tensions or
independently prescribed displacements for the two tendons, without
introducing distributed tendon--backbone interaction forces as unknowns.

\item \textbf{Residual-stabilized explicit propagation.}
After spatial reduction, we prescribe decay laws for the balance
and constraint residuals. Analytical time differentiation yields
a closed-form jerk expression evaluated by one linear solve per
explicit update. The predicted
backbone shapes agree with GVS at the times shown. At the largest step in the residual-stability study
(\(50\,\mu\mathrm{s}\)), the scheme keeps the dynamics residual
bounded in all four cases. Updates average \(0.0984\,\mathrm{ms}\)
in the timing benchmark, about one-twelfth the GVS update time.

\item \textbf{Experimental validation of full-backbone motion prediction.}
We validate the model's ability to predict full-backbone dynamic motion
directly from tendon displacements on hardware. Across four trials
spanning slow ramp, rapid step, and oscillatory tendon-displacement inputs, the normalized
mean backbone-position error stays below \(2.4\%\) throughout the
ramp and oscillatory trials and peaks at \(4.9\%\) during the rapid
step transient.
\end{enumerate}

\section{Problem Statement}
\begin{figure}[!t]
\centering
\includegraphics[width=0.92\columnwidth]{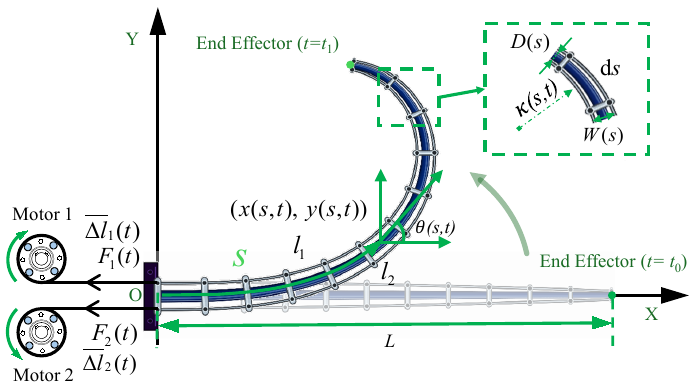}
\caption{The studied tendon-driven continuum robot.}
\label{fig:studied-manipulator}
\end{figure}

\subsection{Studied Manipulator}

As shown in Fig.~\ref{fig:studied-manipulator}, we consider a
planar, axially compressible and shear-free tendon-driven continuum robot with a
straight and stress-free reference configuration. Let \(s\in[0,L]\)
denote the reference arc-length coordinate of the backbone and \(t\)
denote time. Two tendons are routed longitudinally on opposite sides of
the backbone. Tendon friction is neglected, and the robot is actuated
by prescribing the histories of either the spatially uniform tendon
tensions \(F_1(t),F_2(t)\geq0\) or the tendon displacements
\(\overline{\Delta l}_1(t),\overline{\Delta l}_2(t)\). The prescribed axial and bending stiffnesses \(EA(s)\) and \(EI(s)\),
tendon-routing diameter \(W(s)\), and translational and
cross-sectional rotary inertia distributions \(\rho(s)A(s)\) and
\(\rho(s)I(s)\) may vary along the backbone. The robot may also be subjected to prescribed signed distributed loads
\(q_x(s)\) and \(q_y(s)\), defined per unit reference length and acting
in the fixed global Cartesian directions.

\subsection{Objective}

The objective is to establish a stable Cartesian dynamic model suitable for real-time computation that maps the histories of applied tendon forces or tendon displacements directly to the dynamic response of the robot, while accounting for axial compression, bending, distributed loading, and spatially varying mechanical and geometric properties.

\section{Methodology}

\subsection{Cartesian Variational Formulation}
\label{sec:cartesian-variational-formulation}

Let
\(\mathcal F=\{O;\hat{\mathbf x},\hat{\mathbf y}\}\)
denote a fixed global Cartesian frame. The origin \(O\) is placed at
the robot base. The backbone centerline is represented by
\([x(s,t),y(s,t)]^{\mathbf T}\). The clamped-base conditions are
\begin{equation}
\small
\begin{aligned}
x(0,t)&=0,
&
y(0,t)&=0,
&
y_s(0,t)&=0.
\end{aligned}
\label{eq:dynamic-base-conditions}
\end{equation}
A
subscript \(s\) denotes differentiation with respect to \(s\), and an
overdot denotes differentiation with respect to time. Admissible configurations satisfy
\(x_s^2(s,t)+y_s^2(s,t)>0\) throughout the space--time domain,
together with \(x_s(0,t)>0\). The axial stretch ratio and bending strain are
\begin{equation}
\small
\begin{aligned}
\lambda
&=
\sqrt{x_s^2+y_s^2},
&
\kappa
&=
\frac{x_sy_{ss}-y_sx_{ss}}
     {x_s^2+y_s^2}.
\end{aligned}
\label{eq:dynamic-cartesian-strains}
\end{equation}
Under shear-free kinematics, the cross-sectional orientation
follows the backbone tangent,
\(\theta(s,t)=\operatorname{atan2}(y_s,x_s)\), and
\(\kappa=\theta_s\). Its angular
velocity and acceleration are
\begin{equation}\small
\begin{aligned}
\dot{\theta}&
=
\frac{x_s\dot y_s-y_s\dot x_s}
     {x_s^2+y_s^2},\\
\ddot{\theta}
&=
\frac{x_s\ddot y_s-y_s\ddot x_s}
     {x_s^2+y_s^2}
-
2\frac{
(x_s\dot x_s+y_s\dot y_s)
(x_s\dot y_s-y_s\dot x_s)}
{(x_s^2+y_s^2)^2}.
\end{aligned}
\label{eq:dynamic-angular-acceleration}
\end{equation}
Following the approximate tendon-displacement formulation in \cite{wu2026lightweight}, the two tendon displacements are
\begin{equation}
\small
\begin{aligned}
\Delta l_1(t)
&=
-\int_0^L
\left(
\lambda-1-\frac{W(s)}{2}\kappa
\right)\mathrm ds,
\\
\Delta l_2(t)
&=
-\int_0^L
\left(
\lambda-1+\frac{W(s)}{2}\kappa
\right)\mathrm ds.
\end{aligned}
\label{eq:dynamic-tendon-displacements}
\end{equation}
The kinetic energy contains the translational kinetic energy of the
backbone centerline and the rotary kinetic energy of the cross sections:
\begin{equation}
\small
T
=
\frac12\int_0^L
\left[
\rho(s)A(s)(\dot x^2+\dot y^2)
+
\rho(s)I(s)\dot\theta^2
\right]\mathrm ds.
\label{eq:dynamic-kinetic-energy}
\end{equation}
For prescribed tendon forces, the elastic energy, tendon-induced
potential, and distributed-load potential give
\begin{equation}
\small
\begin{aligned}
\Pi[x,y;t]
=
\int_0^L\Bigg[
&
\frac{EA(s)}{2}(\lambda-1)^2
+
\frac{EI(s)}{2}\kappa^2+
F_{\Sigma}(\lambda-1)
\\
&-
\frac{W(s)}{2}F_{\Delta}\kappa-
q_x(s)(x-s)
-
q_y(s)y
\Bigg]\mathrm ds.
\end{aligned}
\label{eq:dynamic-potential-energy}
\end{equation}
where the sum and difference of two tendon forces are defined as
\(F_{\Sigma}(t)=F_1(t)+F_2(t)\) and
\(F_{\Delta}(t)=F_1(t)-F_2(t)\), respectively.
The dynamic configuration follows from Hamilton's principle,
\begin{equation}
\small
\delta\mathcal S
=
\delta
\int_{t_0}^{t_1}
\left(
T-\Pi
\right)\mathrm dt
=
0,
\label{eq:hamilton-principle}
\end{equation}
where the temporal endpoint variations vanish. The exact variations of
the deformation measures are
\begin{equation*}
\small
\begin{aligned}
\delta\lambda
&=
\frac{x_s\delta x_s+y_s\delta y_s}{\lambda},\ 
\delta\theta
=
\frac{x_s\delta y_s-y_s\delta x_s}
     {x_s^2+y_s^2},\\
\delta\kappa&
={}
\frac{
y_{ss}\delta x_s-x_{ss}\delta y_s
-y_s\delta x_{ss}+x_s\delta y_{ss}}
{x_s^2+y_s^2}
\\
&-
\frac{
2\kappa
\left(
x_s\delta x_s+y_s\delta y_s
\right)}
{x_s^2+y_s^2}.
\end{aligned}
\label{eq:dynamic-curvature-variation}
\end{equation*}
The first variation of the potential energy is therefore
\begin{equation*}
\small
\begin{aligned}
\delta\Pi 
= \!\!
\int_0^L \!\! \Bigg\{ \!
&
\left[
EA(s)(\lambda-1)+F_{\Sigma}
\right]\delta\lambda+
\left[
EI(s)\kappa
-
\frac{W(s)}{2}F_{\Delta}
\right]\!\delta\kappa
\\
&-
q_x(s)\delta x
-
q_y(s)\delta y
\Bigg\}\mathrm ds.
\end{aligned}
\label{eq:dynamic-potential-variation}
\end{equation*}
For compactness, let \(\psi\) denote the integrand of
\eqref{eq:dynamic-potential-energy}. Collecting the coefficients of
\(\delta x_s\), \(\delta y_s\), \(\delta x_{ss}\), and
\(\delta y_{ss}\) gives
\begin{equation}
\small
\begin{aligned}
\frac{\partial\psi}{\partial x_s}
={}&
\left[
EA(s)(\lambda-1)+F_{\Sigma}
\right]\frac{x_s}{\lambda}
\\
&+
\left[
EI(s)\kappa-\frac{W(s)}{2}F_{\Delta}
\right]
\frac{y_{ss}-2\kappa x_s}{\lambda^2},
\\[1mm]
\frac{\partial\psi}{\partial y_s}
={}&
\left[
EA(s)(\lambda-1)+F_{\Sigma}
\right]\frac{y_s}{\lambda}
\\
&-
\left[
EI(s)\kappa-\frac{W(s)}{2}F_{\Delta}
\right]
\frac{x_{ss}+2\kappa y_s}{\lambda^2},\\
\frac{\partial\psi}{\partial x_{ss}}
={}&
-
\left[
EI(s)\kappa-\frac{W(s)}{2}F_{\Delta}
\right]
\frac{y_s}{\lambda^2},
\\
\frac{\partial\psi}{\partial y_{ss}}
={}&
\left[
EI(s)\kappa-\frac{W(s)}{2}F_{\Delta}
\right]
\frac{x_s}{\lambda^2}.
\end{aligned}
\label{eq:dynamic-second-gradient-coefficients}
\end{equation}
After integration by parts with respect to time, Hamilton's principle
gives the exact dynamic weak form
\begin{equation}
\small
\begin{aligned}
0
=
\int_0^L\Bigg\{
&
\rho(s)A(s)
\left(
\ddot x\,\delta x+\ddot y\,\delta y
\right)+
\rho(s)I(s)\ddot\theta
\frac{x_s\delta y_s-y_s\delta x_s}
     {x_s^2+y_s^2}
\\
&+
\frac{\partial\psi}{\partial x_s}\delta x_s
+
\frac{\partial\psi}{\partial y_s}\delta y_s+
\frac{\partial\psi}{\partial x_{ss}}\delta x_{ss}
+
\frac{\partial\psi}{\partial y_{ss}}\delta y_{ss}
\\
&-
q_x(s)\delta x
-
q_y(s)\delta y
\Bigg\}\mathrm ds.
\end{aligned}
\label{eq:exact-dynamic-weak-form}
\end{equation}
Spatial integration by parts of
\eqref{eq:exact-dynamic-weak-form} transfers all derivatives from the
admissible variations. Since the interior variations \(\delta x\) and
\(\delta y\) are arbitrary, the exact equations of motion are
\begin{equation}
\small
\begin{aligned}
0
={}&
\frac{\partial}{\partial s}
\left(
\frac{\partial\psi}{\partial x_s}
-
\rho(s)I(s)\ddot\theta
\frac{y_s}{\lambda^2}
\right)
-
\frac{\partial^2}{\partial s^2}
\left(
\frac{\partial\psi}{\partial x_{ss}}
\right)
\\
&+
q_x(s)
-
\rho(s)A(s)\ddot x,
\\[1mm]
0
={}&
\frac{\partial}{\partial s}
\left(
\frac{\partial\psi}{\partial y_s}
+
\rho(s)I(s)\ddot\theta
\frac{x_s}{\lambda^2}
\right)
-
\frac{\partial^2}{\partial s^2}
\left(
\frac{\partial\psi}{\partial y_{ss}}
\right)
\\
&+
q_y(s)
-
\rho(s)A(s)\ddot y.
\end{aligned}
\label{eq:exact-dynamic-field-equations}
\end{equation}
All spatially varying properties remain inside the indicated spatial
derivatives. In the absence of additional concentrated tip forces and moments,
the natural boundary conditions are
\begin{equation}
\small
\begin{aligned}
0
={}&
\left[
\frac{\partial\psi}{\partial x_s}
-
\rho(s)I(s)\ddot\theta\frac{y_s}{\lambda^2}
-
\frac{\partial}{\partial s}
\left(
\frac{\partial\psi}{\partial x_{ss}}
\right)
\right]_{s=L},
\\
0
={}&
\left[
\frac{\partial\psi}{\partial y_s}
+
\rho(s)I(s)\ddot\theta\frac{x_s}{\lambda^2}
-
\frac{\partial}{\partial s}
\left(
\frac{\partial\psi}{\partial y_{ss}}
\right)
\right]_{s=L},
\\
0
={}&
\left[
EI(s)\kappa
-
\frac{W(s)}{2}F_{\Delta}
\right]_{s=L}.
\end{aligned}
\label{eq:exact-dynamic-tip-conditions}
\end{equation}
The prescribed base conditions eliminate the corresponding boundary
terms. The remaining term associated with \(\delta x_s(0,t)\) vanishes
because \(y_s(0,t)=0\); hence, no additional base-slope condition is
required.

\subsection{Post-Variational Galerkin--Tau Reduction}
\label{sec:post-variational-galerkin-tau}
To precompute the spatial coefficients, we expand the reciprocal metric
factors in the variational fluxes before Galerkin--Tau projection.
The order-\(P\) Taylor expansion is
\begin{equation}
\small
\begin{aligned}
(x_s^2+y_s^2)^{-m}
&\approx
\mathcal T_m^{(P)}
=
\sum_{p=0}^{P}
\binom{-m}{p}
\left(
x_s^2+y_s^2-1
\right)^p,
\\
m
&\in
\left\{
\frac{1}{2},1,2,3
\right\},\ P\geq1.
\end{aligned}
\label{eq:dynamic-taylor-kernel}
\end{equation}
For the considered compressive regime \(0<\lambda\leq1\), the series
converges because
\(\left|x_s^2+y_s^2-1\right|<1\). The replacement is applied to the
variational fluxes before spatial differentiation, using the same
order \(P\) in the field equations and natural boundary conditions.
The truncated coefficients are
\begin{equation}
\small
\begin{aligned}
\left[
\frac{\partial\psi}{\partial x_s}
\right]_P
\!\!\!\!={}&
EA(s)x_s
\left(
1-\mathcal T_{1/2}^{(P)}
\right)
+
EI(s)
\Big[
(x_sy_{ss}-y_sx_{ss})y_{ss}
\\
&
\mathcal T_2^{(P)}
-
2(x_sy_{ss}-y_sx_{ss})^2x_s
\mathcal T_3^{(P)}
\Big]
+
F_{\Sigma}x_s\mathcal T_{1/2}^{(P)}
\\
&-
W(s)F_{\Delta}
\Big[
\frac{1}{2}y_{ss}\mathcal T_1^{(P)}
-
(x_sy_{ss}-y_sx_{ss})x_s
\mathcal T_2^{(P)}
\Big],\\
\left[
\frac{\partial\psi}{\partial y_s}
\right]_P
\!\!\!\!={}&
EA(s)y_s
\left(
1-\mathcal T_{1/2}^{(P)}
\right)
+
EI(s)
\Big[
-(x_sy_{ss}-y_sx_{ss})
\\
&
x_{ss}
\mathcal T_2^{(P)}-
2(x_sy_{ss}-y_sx_{ss})^2y_s
\mathcal T_3^{(P)}
\Big]
+
F_{\Sigma}y_s\mathcal T_{1/2}^{(P)}
\\
&+
W(s)F_{\Delta}
\Big[
\frac{1}{2}x_{ss}\mathcal T_1^{(P)}
+
(x_sy_{ss}-y_sx_{ss})y_s
\mathcal T_2^{(P)}
\Big],\\
\left[
\frac{\partial\psi}{\partial x_{ss}}
\right]_P
={}&\!\!
-EI(s)(x_sy_{ss}-y_sx_{ss})y_s
\mathcal T_2^{(P)}+
\frac{W(s)}{2}F_{\Delta}y_s
\mathcal T_1^{(P)},
\\[1mm]
\left[
\frac{\partial\psi}{\partial y_{ss}}
\right]_P
\!\!
={}&\!
EI(s)(x_sy_{ss}-y_sx_{ss})x_s
\mathcal T_2^{(P)}-
\frac{W(s)}{2}F_{\Delta}x_s
\mathcal T_1^{(P)}.
\end{aligned}
\label{eq:dynamic-truncated-second-gradient-coefficients}
\end{equation}
The rotary-inertia factor is approximated by
\begin{equation*}
\small
\begin{aligned}
\left[
\frac{\ddot{\theta}}{\lambda^2}
\right]_P\!\!\!\!\!\!
=&
(x_s\ddot y_s-y_s\ddot x_s)
\mathcal T_2^{(P)}
-
2
(x_s\dot x_s+y_s\dot y_s)
(x_s\dot y_s-y_s\dot x_s)
\mathcal T_3^{(P)}.
\end{aligned}
\label{eq:dynamic-truncated-rotary-inertia}
\end{equation*}
The truncated strong equations are therefore
\begin{equation}
\small
\begin{aligned}
0
={}&
\frac{\partial}{\partial s}
\left\{
\left[
\frac{\partial\psi}{\partial x_s}
\right]_P
-
\rho(s)I(s)y_s
\left[
\frac{\ddot{\theta}}{\lambda^2}
\right]_P
\right\}
\\
&-
\frac{\partial^2}{\partial s^2}
\left\{
\left[
\frac{\partial\psi}{\partial x_{ss}}
\right]_P
\right\}
+
q_x(s)
-
\rho(s)A(s)\ddot x,
\\[1mm]
0
={}&
\frac{\partial}{\partial s}
\left\{
\left[
\frac{\partial\psi}{\partial y_s}
\right]_P
+
\rho(s)I(s)x_s
\left[
\frac{\ddot{\theta}}{\lambda^2}
\right]_P
\right\}
\\
&-
\frac{\partial^2}{\partial s^2}
\left\{
\left[
\frac{\partial\psi}{\partial y_{ss}}
\right]_P
\right\}
+
q_y(s)
-
\rho(s)A(s)\ddot y.
\end{aligned}
\label{eq:truncated-dynamic-field-equations}
\end{equation}
The corresponding free-tip force  and moment conditions are
\begin{equation}
\small
\begin{aligned}
0
={}&
\left[
\left[
\frac{\partial\psi}{\partial x_s}
\right]_P
-
\rho(s)I(s)y_s
\left[
\frac{\ddot{\theta}}{\lambda^2}
\right]_P
-
\frac{\partial}{\partial s}
\left[
\frac{\partial\psi}{\partial x_{ss}}
\right]_P
\right]_{s=L},
\\
0
={}&
\left[
\left[
\frac{\partial\psi}{\partial y_s}
\right]_P
+
\rho(s)I(s)x_s
\left[
\frac{\ddot{\theta}}{\lambda^2}
\right]_P
-
\frac{\partial}{\partial s}
\left[
\frac{\partial\psi}{\partial y_{ss}}
\right]_P
\right]_{s=L},\\
0={}&\left[
EI(s)(x_sy_{ss}-y_sx_{ss})
\mathcal T_2^{(P)}
-
\frac{W(s)}{2}F_{\Delta}
\mathcal T_1^{(P)}
\right]_{s=L}
.
\end{aligned}
\label{eq:truncated-dynamic-tip-moment-condition}
\end{equation}
For polynomial order \(n\), the centerline is approximated by
\begin{equation}
\small
\begin{aligned}
x(s,t)
&=
s+\sum_{i=1}^{n}a_i(t)s^i,
\ 
y(s,t)
=
\sum_{i=2}^{n}b_i(t)s^i,
\\
\mathbf c(t)
&=
\begin{bmatrix}
a_1,\ldots,a_n,b_2,\ldots,b_n
\end{bmatrix}^{\mathbf T}
\in\mathbb R^{2n-1}.
\end{aligned}
\label{eq:dynamic-cartesian-polynomial}
\end{equation}
This approximation satisfies the essential base conditions
\eqref{eq:dynamic-base-conditions} identically.
Let \(\mathcal E_x^{(P)}(s,t)\) and
\(\mathcal E_y^{(P)}(s,t)\) denote the two right-hand sides of
\eqref{eq:truncated-dynamic-field-equations} after substitution of
\eqref{eq:dynamic-cartesian-polynomial}. Their strong-form Galerkin
projections are
\begin{equation}
\small
\begin{aligned}
\mathcal G_{x,r}^{(P)}
&=
\int_0^L
s^r\mathcal E_x^{(P)}(s,t)\,\mathrm ds,
&&
r=1,\ldots,n,
\\
\mathcal G_{y,r}^{(P)}
&=
\int_0^L
s^r\mathcal E_y^{(P)}(s,t)\,\mathrm ds,
&&
r=2,\ldots,n.
\end{aligned}
\label{eq:complete-strong-dynamic-projections}
\end{equation}
Let \(\mathcal B_x^{(P)}\), \(\mathcal B_y^{(P)}\), and
\(\mathcal B_M^{(P)}\) denote the right-hand sides of 
\eqref{eq:truncated-dynamic-tip-moment-condition}. The rows
\(\mathcal G_{x,n}^{(P)}\),
\(\mathcal G_{y,n-1}^{(P)}\), and
\(\mathcal G_{y,n}^{(P)}\)
are omitted and replaced by
\(\mathcal B_x^{(P)}\),
\(\mathcal B_y^{(P)}\), and
\(\mathcal B_M^{(P)}\).
The resulting reduced dynamic model is
\begin{equation}
\small
\begin{aligned}
\mathbf R_d^{(P)}
=
\Big[
&
\mathcal G_{x,1}^{(P)},\ldots,
\mathcal G_{x,n-1}^{(P)},\
\mathcal G_{y,2}^{(P)},\ldots,
\mathcal G_{y,n-2}^{(P)},
\\
&
\mathcal B_x^{(P)},
\mathcal B_y^{(P)},
\mathcal B_M^{(P)}
\Big]^{\mathbf T}
=
\mathbf 0.
\end{aligned}
\label{eq:reduced-dynamic-residual}
\end{equation}
It contains
\((n-1)+(n-3)+3=2n-1\) equations, equal to the dimension of
\(\mathbf c\). Following the same strategy stated in \cite{yang2026lightweightC}, we separate the
unknown coefficients $\mathbf c(t)$ in \eqref{eq:reduced-dynamic-residual} from the prescribed spatial properties (\(EA(s)\), \(EI(s)\), \(\rho(s)A(s)\), \(\rho(s)I(s)\), \(W(s)\)) of the robot and external load profiles (\(q_x(s)\) and \(q_y(s)\)), condensing the spatial integrals into offline-precomputed vectors.

\subsection{Real-Time Explicit Stabilized Dynamics}
\label{sec:Real-Time-Stabilized-Dynamics}
\subsubsection{Tendon-Force-Driven Dynamics}
The tip-moment row is independent of
\(\ddot{\mathbf c}\), while the two Cartesian tip-force rows contain
only one independent rotary-inertia acceleration direction. Define
\begin{equation}
\small
\begin{aligned}
\mathcal B_{\parallel}^{(P)}
&=
x_s(L,t)\mathcal B_x^{(P)}
+
y_s(L,t)\mathcal B_y^{(P)},
\\
\mathcal B_{\perp}^{(P)}
&=
-y_s(L,t)\mathcal B_x^{(P)}
+
x_s(L,t)\mathcal B_y^{(P)}.
\end{aligned}
\label{eq:dynamic-tip-force-combinations}
\end{equation}
Since the determinant of this transformation is
\(\lambda^2(L,t)>0\), it is equivalent to the original Cartesian
tip-force conditions. The rotary-inertia terms cancel from
\(\mathcal B_{\parallel}^{(P)}\) and remain in
\(\mathcal B_{\perp}^{(P)}\). Hence,
\eqref{eq:reduced-dynamic-residual} can be partitioned as
\begin{equation}
\small
\begin{aligned}
\mathbf r^{(P)}
&=
\Big[
\mathcal G_{x,1}^{(P)},\ldots,
\mathcal G_{x,n-1}^{(P)},\
\mathcal G_{y,2}^{(P)},\ldots,
\mathcal G_{y,n-2}^{(P)},\
\mathcal B_{\perp}^{(P)}
\Big]^{\mathbf T}
\in\mathbb R^{2n-3},
\\
\mathbf g^{(P)}
&=
\begin{bmatrix}
\mathcal B_{\parallel}^{(P)}
&
\mathcal B_M^{(P)}
\end{bmatrix}^{\mathbf T}
\in\mathbb R^2.
\end{aligned}
\label{eq:dynamic-differential-algebraic-partition}
\end{equation}
This is an invertible row transformation of the single residual
\(\mathbf R_d^{(P)}\), with \(\mathbf r^{(P)}\) containing the
differential equations and \(\mathbf g^{(P)}\) the configuration-level
algebraic conditions. The two blocks in
\eqref{eq:dynamic-differential-algebraic-partition} are advanced
directly by
\begin{equation}
\small
\begin{aligned}
\left(
\frac{\mathrm d}{\mathrm dt}+k_d
\right)\mathbf r^{(P)}=
\mathbf0,\ 
\left(
\frac{\mathrm d}{\mathrm dt}+k_g
\right)^3\mathbf g^{(P)}=
\mathbf0,
\ 
k_d,k_g>0.
\end{aligned}
\label{eq:force-driven-exponential-stabilization}
\end{equation}
For positive gains, the reduced residuals decay in continuous time. Expanding
\eqref{eq:force-driven-exponential-stabilization} gives the analytic
jerk system
\begin{equation}
\small
\begin{aligned}
&
\begin{bmatrix}
\mathbf r_{\ddot{\mathbf c}}^{(P)}
\\
\mathbf g_{\mathbf c}^{(P)}
\end{bmatrix}
\dddot{\mathbf c}=
-
\begin{bmatrix}
\begin{gathered}
\mathbf r_{\mathbf c}^{(P)}\dot{\mathbf c}
+
\mathbf r_{\dot{\mathbf c}}^{(P)}\ddot{\mathbf c}
\\
+
\mathbf r_{F_{\Sigma}}^{(P)}\dot F_{\Sigma}
+
\mathbf r_{F_{\Delta}}^{(P)}\dot F_{\Delta}
+
k_d\mathbf r^{(P)}
\end{gathered}
\\[3mm]
\begin{gathered}
\widehat{\mathbf g}^{(3)}
+
3k_g
\dfrac{\mathrm d^2\mathbf g^{(P)}}{\mathrm dt^2}
\\
+
3k_g^2
\dfrac{\mathrm d\mathbf g^{(P)}}{\mathrm dt}
+
k_g^3\mathbf g^{(P)}
\end{gathered}
\end{bmatrix},
\end{aligned}
\label{eq:force-driven-jerk-system}
\end{equation}
where the analytical Jacobians are
\begin{equation*}
\small
\begin{aligned}
\mathbf r_{\xi}^{(P)}
&:=
\frac{\partial\mathbf r^{(P)}}{\partial\xi},\ \xi
\in
\left\{
\mathbf c,\dot{\mathbf c},\ddot{\mathbf c},
F_{\Sigma},F_{\Delta}
\right\},
\\
\mathbf g_{\mathbf c}^{(P)}&:=
\frac{\partial\mathbf g^{(P)}}{\partial\mathbf c},\ \widehat{\mathbf g}^{(j)}:=
\frac{\mathrm d^j\mathbf g^{(P)}}{\mathrm dt^j}
-
\mathbf g_{\mathbf c}^{(P)}
\mathbf c^{(j)},
\ 
j\in\{2,3\}.
\end{aligned}
\end{equation*}
The time-independent distributed loads \(q_x(s)\) and \(q_y(s)\)
remain in \(\mathbf r^{(P)}\) but generate no separate time-derivative
terms. Local advancement requires the coefficient matrix in
\eqref{eq:force-driven-jerk-system} to be nonsingular. A consistent
initial configuration and velocity satisfy
\[
\mathbf g^{(P)}(t_0)=\mathbf0,
\ 
\frac{\mathrm d\mathbf g^{(P)}}{\mathrm dt}(t_0)=\mathbf0.
\]
Enforcing
\(\mathbf r^{(P)}(t_0)=\mathbf0\) and
\(\mathrm d^2\mathbf g^{(P)}/\mathrm dt^2(t_0)=\mathbf0\)
then determines the initial acceleration from
\begin{equation*}
\small
\left[
\begin{array}{c}
\mathbf r_{\ddot{\mathbf c}}^{(P)}
\\
\mathbf g_{\mathbf c}^{(P)}
\end{array}
\right]_{t=t_0}
\ddot{\mathbf c}_0
=
-
\begin{bmatrix}
\left.
\mathbf r^{(P)}
\right|_{t=t_0,\,
\ddot{\mathbf c}=\mathbf0}
\\[1mm]
\widehat{\mathbf g}_0^{(2)}
\end{bmatrix}.
\label{eq:force-driven-initial-acceleration}
\end{equation*}
The resulting jerk is integrated explicitly to update
\(\mathbf c\), \(\dot{\mathbf c}\), and
\(\ddot{\mathbf c}\). Each time step requires one solve of an analytically assembled
\((2n-1)\times(2n-1)\) linear system. The prescribed tendon-force
histories must be three times differentiable, while \(k_d\) and
\(k_g\) control numerical residual decay rather than physical damping.

\subsubsection{Tendon-Displacement-Driven Dynamics}
\label{sec:tendon-displacement-driven-dynamics}

Using \eqref{eq:dynamic-tendon-displacements}, define
\begin{equation*}
\small
\mathbf h[x,y,t]
:=
\begin{bmatrix}
h_1[x,y,t]
\\
h_2[x,y,t]
\end{bmatrix}
=
\begin{bmatrix}
\Delta l_1[x,y]-\overline{\Delta l}_1(t)
\\
\Delta l_2[x,y]-\overline{\Delta l}_2(t)
\end{bmatrix}
=
\mathbf0.
\end{equation*}
Let \(\Pi_0\) denote
\eqref{eq:dynamic-potential-energy} without the tendon-force terms.
Introducing the independent multiplier vector
\(\boldsymbol{\eta}(t)
=
[\eta_1(t),\eta_2(t)]^{\mathbf T}\)
gives
\begin{equation}
\small
\widetilde{\Pi}
[x,y,\boldsymbol{\eta};t]
=
\Pi_0[x,y]
+
\boldsymbol{\eta}^{\mathbf T}\mathbf h[x,y,t].
\label{eq:dynamic-displacement-constrained-potential}
\end{equation}
The multiplier vector is retained as an independent algebraic
unknown enforcing \(\mathbf h=\mathbf0\). At Taylor order \(P\), the prescribed constraints become
\begin{equation}
\small
\begin{aligned}
h_1^{(P)}(\mathbf c,t)
={}&
-\int_0^L
\left(
[\lambda-1]_P
-
\frac{W(s)}{2}[\kappa]_P
\right)\mathrm ds
-
\overline{\Delta l}_1(t),
\\
h_2^{(P)}(\mathbf c,t)
={}&
-\int_0^L
\left(
[\lambda-1]_P
+
\frac{W(s)}{2}[\kappa]_P
\right)\mathrm ds
-
\overline{\Delta l}_2(t),
\\
\mathbf h^{(P)}
={}&
\begin{bmatrix}
h_1^{(P)}&h_2^{(P)}
\end{bmatrix}^{\mathsf T}
=
\mathbf0,
\end{aligned}
\label{eq:dynamic-tendon-displacement-constraints}
\end{equation}
where
\begin{equation*}
\small
\begin{aligned}
[\lambda-1]_P
&:=
\sum_{p=1}^{P}
\binom{1/2}{p}
\left(x_s^2+y_s^2-1\right)^p,
\\
[\kappa]_P
&:=
(x_sy_{ss}-y_sx_{ss})
\mathcal T_1^{(P)}.
\end{aligned}
\end{equation*}
These global constraints require no additional Galerkin weighting.
Exact variation of
\eqref{eq:dynamic-displacement-constrained-potential}, followed by the
same post-variational truncation and Galerkin--Tau reduction, gives the
constrained mechanical residual. Applying the tangential--normal transformation in
\eqref{eq:dynamic-tip-force-combinations} and the row partition in
\eqref{eq:dynamic-differential-algebraic-partition} yields
$
\widetilde{\mathbf R}_d^{(P)}
=
\begin{bmatrix}
\widetilde{\mathbf r}^{(P)}
\\
\widetilde{\mathbf g}^{(P)}
\end{bmatrix}
=
\mathbf0,
$
where
$
\widetilde{\mathbf r}^{(P)}
=
\widetilde{\mathbf r}^{(P)}
\left(
\mathbf c,\dot{\mathbf c},
\ddot{\mathbf c},\boldsymbol{\eta}
\right)
\in\mathbb R^{2n-3},\ 
\widetilde{\mathbf g}^{(P)}
=
\widetilde{\mathbf g}^{(P)}
\left(
\mathbf c,\boldsymbol{\eta}
\right)
\in\mathbb R^2.
$
Because
\eqref{eq:dynamic-displacement-constrained-potential}
is linear in \(\boldsymbol{\eta}\), the constrained mechanical
residuals are affine in \(\boldsymbol{\eta}\). The first relation in
\eqref{eq:force-driven-exponential-stabilization} applies directly to
\(\widetilde{\mathbf r}^{(P)}\). The additional displacement-driven
conditions are
\begin{equation}
\small
\begin{aligned}
\left(
\frac{\mathrm d}{\mathrm dt}+k_g
\right)\widetilde{\mathbf g}^{(P)}
=
\mathbf0, \left(
\frac{\mathrm d}{\mathrm dt}+k_h
\right)^3\mathbf h^{(P)}
=
\mathbf0,
\ 
k_h>0.
\end{aligned}
\label{eq:displacement-driven-additional-stabilization}
\end{equation}
The first derivative of
\(\widetilde{\mathbf g}^{(P)}\) exposes
\(\dot{\boldsymbol{\eta}}\), while the third derivative of
\(\mathbf h^{(P)}\) exposes \(\dddot{\mathbf c}\).
Using the same differential-row expansion as
\eqref{eq:force-driven-jerk-system} gives the bordered system
\begin{equation}
\small
\begin{aligned}
&
\begin{bmatrix}
\widetilde{\mathbf r}_{\ddot{\mathbf c}}^{(P)}
&
\widetilde{\mathbf r}_{\boldsymbol{\eta}}^{(P)}
\\
\mathbf0
&
\widetilde{\mathbf g}_{\boldsymbol{\eta}}^{(P)}
\\
\mathbf h_{\mathbf c}^{(P)}
&
\mathbf0
\end{bmatrix}
\begin{bmatrix}
\dddot{\mathbf c}
\\
\dot{\boldsymbol{\eta}}
\end{bmatrix}=
-
\begin{bmatrix}
\begin{gathered}
\widetilde{\mathbf r}_{\mathbf c}^{(P)}
\dot{\mathbf c}
+
\widetilde{\mathbf r}_{\dot{\mathbf c}}^{(P)}
\ddot{\mathbf c}
+
k_d\widetilde{\mathbf r}^{(P)}
\end{gathered}
\\[2mm]
\widetilde{\mathbf g}_{\mathbf c}^{(P)}
\dot{\mathbf c}
+
k_g\widetilde{\mathbf g}^{(P)}
\\[2mm]
\begin{gathered}
\widehat{\mathbf h}^{(3)}
+
3k_h
\dfrac{\mathrm d^2\mathbf h^{(P)}}{\mathrm dt^2}
\\
+
3k_h^2
\dfrac{\mathrm d\mathbf h^{(P)}}{\mathrm dt}
+
k_h^3\mathbf h^{(P)}
\end{gathered}
\end{bmatrix},
\end{aligned}
\label{eq:displacement-driven-jerk-system}
\end{equation}
where the analytical Jacobians are
\begin{equation*}
\small
\begin{aligned}
\widetilde{\mathbf r}_{\boldsymbol{\eta}}^{(P)}
&:=
\frac{\partial\widetilde{\mathbf r}^{(P)}}
{\partial\boldsymbol{\eta}},\ 
\widetilde{\mathbf g}_{\boldsymbol{\eta}}^{(P)}:=
\frac{\partial\widetilde{\mathbf g}^{(P)}}
{\partial\boldsymbol{\eta}},
\\
\mathbf h_{\mathbf c}^{(P)}
&:=
\frac{\partial\mathbf h^{(P)}}{\partial\mathbf c},\ 
\widehat{\mathbf h}^{(j)}:=
\frac{\mathrm d^j\mathbf h^{(P)}}{\mathrm dt^j}
-
\mathbf h_{\mathbf c}^{(P)}
\mathbf c^{(j)},
\ 
j\in\{2,3\}.
\end{aligned}
\end{equation*}
The multiplier columns follow from the exact constrained variation
before truncation, whereas \(\mathbf h_{\mathbf c}^{(P)}\) is
differentiated from the independently truncated constraint values.
No transpose relation between these blocks is imposed at finite \(P\). Local advancement requires the bordered coefficient matrix in
\eqref{eq:displacement-driven-jerk-system} to be nonsingular. Under the sign convention in
\eqref{eq:dynamic-displacement-constrained-potential}, the prescribed
tendon-displacement input remains valid only while
\(\eta_i(t)\leq0\), \(i\in\{1,2\}\); a positive multiplier indicates
that maintaining the corresponding displacement constraint would
require compressive tendon action and therefore renders the input
invalid. A consistent initial
configuration and velocity satisfy
\begin{equation*}
\small
\mathbf h^{(P)}(\mathbf c_0,t_0)
=
\mathbf0,
\ 
\frac{\mathrm d\mathbf h^{(P)}}{\mathrm dt}(t_0)
=
\mathbf0.
\label{eq:displacement-driven-initial-kinematics}
\end{equation*}
Enforcing
\(\widetilde{\mathbf r}^{(P)}(t_0)=\mathbf0\),
\(\widetilde{\mathbf g}^{(P)}(t_0)=\mathbf0\), and
\(\mathrm d^2\mathbf h^{(P)}/\mathrm dt^2(t_0)=\mathbf0\)
determines \(\ddot{\mathbf c}_0\) and
\(\boldsymbol{\eta}_0\) from
\begin{equation*}
\small
\begin{aligned}
&
\left[
\begin{array}{cc}
\widetilde{\mathbf r}_{\ddot{\mathbf c}}^{(P)}
&
\widetilde{\mathbf r}_{\boldsymbol{\eta}}^{(P)}
\\
\mathbf0
&
\widetilde{\mathbf g}_{\boldsymbol{\eta}}^{(P)}
\\
\mathbf h_{\mathbf c}^{(P)}
&
\mathbf0
\end{array}
\right]_{t=t_0}
\begin{bmatrix}
\ddot{\mathbf c}_0
\\
\boldsymbol{\eta}_0
\end{bmatrix}
=
-
\begin{bmatrix}
\left.
\widetilde{\mathbf r}^{(P)}
\right|_{
t=t_0,\,
\ddot{\mathbf c}=\mathbf0,\,
\boldsymbol{\eta}=\mathbf0}
\\[2mm]
\left.
\widetilde{\mathbf g}^{(P)}
\right|_{
t=t_0,\,
\boldsymbol{\eta}=\mathbf0}
\\[2mm]
\widehat{\mathbf h}_0^{(2)}
\end{bmatrix}.
\end{aligned}
\label{eq:displacement-driven-initial-state}
\end{equation*}
The resulting jerk and multiplier rates are integrated explicitly.
Each time step requires one analytic
\((2n+1)\times(2n+1)\) linear solve, and the prescribed
tendon-displacement histories must be three times differentiable.

\section{Numerical Simulation and Model Validation}
\label{sec:numerical-validation}

\begin{table}[!t]
\centering
\caption{Parameters and Numerical Settings for Simulations}
\label{tab:simulation-parameters}
\footnotesize
\setlength{\tabcolsep}{2pt}
\renewcommand{\arraystretch}{1.08}
\begin{tabular}{
@{}
p{0.35\columnwidth}
p{0.10\columnwidth}
p{0.35\columnwidth}
p{0.10\columnwidth}
@{}}
\toprule
\textbf{Parameter}
& \textbf{Symbol}
& \textbf{Value or profile}
& \textbf{Unit} \\
\midrule

Backbone length
& \(L\)
& \(0.40\)
& m \\

Young's modulus
& \(E\)
& \(2\times10^{9}\)
& Pa \\

Mass density
& \(\rho\)
& 11970
& \(\mathrm{kg/m^3}\) \\

Diameter profile
& \(D(s)\)
& \(0.006-0.001(s/L)\)
& m \\

Area profile
& \(A(s)\)
& \(\pi D^2(s)/4\)
& \(\mathrm{m^2}\) \\

Second-moment profile
& \(I(s)\)
& \(\pi D^4(s)/64\)
& \(\mathrm{m^4}\) \\

Tendon-routing profile
& \(W(s)\)
& \(0.04-0.03(s/L)^3\)
& m \\

X-axis distributed loading
& \(q_x(s)\)
& \(0\)
& \(\mathrm{N/m}\) \\

Y-axis distributed loading
& \(q_y(s)\)
& \(-\rho gA(s)\)
& \(\mathrm{N/m}\) \\

Calibrated axial stiffness
& $K_A(s)$
& \( 0.005EA(s)\) 
& \(N\) \\

\midrule

Polynomial order
& \(n\)
& 7
& -- \\

Taylor order
& \(P\)
& 5
& -- \\

Time step
& \(\Delta t\)
& \(5\times10^{-5}\)
& s \\

Simulation duration
& \(T\)
& 10
& s \\

Stabilization gains
& \(k_d,k_g\)
& 500, 500
& \(\mathrm{s^{-1}}\) \\

Computing platform
& --
& Intel Core i9-14900HX
& -- \\

\bottomrule
\end{tabular}
\end{table}

The numerical study evaluates model accuracy, residual stability under
time-step variation, and per-update computational cost. Model accuracy
is benchmarked against Geometric Variable Strain (GVS) model ~\cite{mathew2026analytical}. Residual stability is evaluated against conventional explicit Euler
integration, while the computational comparison includes both GVS
and explicit Euler (EE).

\subsection{Simulation Setup}

All simulations use a common force-driven configuration incorporating
axial deformation, nonuniform cross-sectional geometry, varying tendon routing, and distributed loading. The physical and
numerical parameters are summarized in
Table~\ref{tab:simulation-parameters}. Note that \(K_A(s)=0.005EA(s)\)
replaces \(EA(s)\) in the axial strain-energy term of
\eqref{eq:dynamic-potential-energy}. The bending stiffness
remains \(EI(s)\). The four cases differ only in
their tendon-force histories, which are listed in
Table~\ref{tab:force-inputs}. For each case, all compared methods use
identical physical parameters, inputs, initial conditions, and boundary
conditions.
\begin{table}[t]
% \vspace*{0.25cm}
\centering
\scriptsize
\caption{Tendon-Force Input Profiles}\footnotesize
\label{tab:force-inputs}
\renewcommand{\arraystretch}{1.2}

\begin{subtable}[t]{\linewidth}
    \centering
    \caption{\textbf{Case 1: Ramp Input}}
    \begin{tabular}{
        @{}>{\centering\arraybackslash}p{\linewidth}@{}
    }
        \toprule
        $F_1(t)=\begin{cases}
8.125t, & 0\leq t<8\,\mathrm{s},\\
65, & 8\leq t\leq10\,\mathrm{s}.
\end{cases}$, $F_2(t)=\begin{cases}
2.5t, & 0\leq t<2\,\mathrm{s},\\
5, & 2\leq t\leq10\,\mathrm{s}.
\end{cases}$ \\
        \bottomrule
    \end{tabular}
\end{subtable}

\vspace{6pt}
\begin{subtable}[t]{\linewidth}
    \centering
    \caption{\textbf{Case 2: Sinusoidal Excitation}}
    \begin{tabular}{
        @{}>{\centering\arraybackslash}p{\linewidth}@{}
    }
        \toprule
        $F_1(t)\!\!=\!\!\begin{cases}
4t, & 0\leq t<3\mathrm{s},\\
\max\left\{0,12+12.5\sin\left[\frac{12\pi}{7}(t-3)\right]\right\}, & 3\leq t\leq10\mathrm{s}.
\end{cases}$,\\
$F_2(t)=\begin{cases}
2.5t,& 0\leq t<2\mathrm{s},\\
5, & 2\leq t\leq10\mathrm{s}.
\end{cases}$\\
        \bottomrule
    \end{tabular}
\end{subtable}

\vspace{6pt}
\begin{subtable}[t]{\linewidth}
    \centering
    \caption{\textbf{Case 3: High-speed transition}}
    \begin{tabular}{
        @{}>{\centering\arraybackslash}p{\linewidth}@{}
    }
        \toprule
        $F_1(t)=35U(t)$, $F_2(t)=5U(t)$\\
        \bottomrule
    \end{tabular}
\end{subtable}

\vspace{6pt}
\begin{subtable}[t]{\linewidth}
    \centering
    \caption{\textbf{Case 4: Combined Loading}}
    \begin{tabular}{
        @{}>{\centering\arraybackslash}p{\linewidth}@{}
    }
        \toprule
        $F_1\!(t)\!\!=\!\!\begin{cases}
\!\max\!\!\left\{0,(1-e^{-2t})\!\!\left[8.7\!+\!40e^{-0.5t}\!\sin(2t+1)\!\right]\!\right\},
\!\!\!\!\!& 0\leq t<8\mathrm{s},\\
\!8, & 8\leq t\leq10\mathrm{s}.
\end{cases}$ \\
        $F_2(t)=\begin{cases}
\max\{0,2.877+15e^{-0.6t}\sin(2t-2)\},
& 0\leq t<8\mathrm{s},\\
3, & 8\leq t\leq10\mathrm{s}.
\end{cases}$ \\
        \bottomrule
    \end{tabular}
\end{subtable}

\caption*{\scriptsize
    \textbf{Note:}
    $U(\cdot)$ denotes the unit step function.
}
\end{table}

% \begin{table}[!t]
% \centering
% \scriptsize
% \caption{Tendon-Force Input Profiles}
% \label{tab:force-inputs}
% \footnotesize
% \setlength{\tabcolsep}{2pt}
% \renewcommand{\arraystretch}{1.15}
% \begin{tabular}{
% @{}
% p{0.065\columnwidth}
% p{0.36\columnwidth}
% p{0.26\columnwidth}
% p{0.26\columnwidth}
% @{}}
% \toprule
% \textbf{Case}
% & \textbf{Input profile}
% & \(\boldsymbol{F_1(t)}\)
% & \(\boldsymbol{F_2(t)}\) \\
% \midrule

% 1
% & Smooth ramp
% & \(8.125tH_{8}(t)\)
% & \(2.5tH_{2}(t)\) \\

% 2
% & Sinusoidal excitation
% & \(4tH_3(t)+12[1+\sin(\frac{12\pi}{7}(t-3))]U(t-3)\)
% & \(2.5tH_{2}(t)\)  \\

% 3
% & High-speed transition
% & \(35U(t)\)
% & \(5U(t)\) \\

% 4
% & Combined loading
% & \([3.09+15e^{-0.6t}\sin(2t-2)]H_2(t)+3U(t-8.5)\)
% & \([3.09+15e^{-0.6t}\sin(2t-2)]H_2(t)+3U(t-8.5)\) \\

% \bottomrule
% \end{tabular}
% % \vspace{5pt}
% \noindent
% \parbox{\columnwidth}{%
% \scriptsize
% \textbf{Note:}
% \(U(\cdot)\) denotes the step function, and
% \(H_a(t)=U(t)-U(t-a)\). 
% }
% \end{table}

\subsection{Numerical Results and Analysis}

\subsubsection{Model Accuracy}

\begin{figure*}[t]
\centering
\captionsetup[subfloat]{font=scriptsize}
\subfloat[\scriptsize Case 1
\label{fig:force-response-1}]
{\includegraphics[width=0.25\textwidth]
{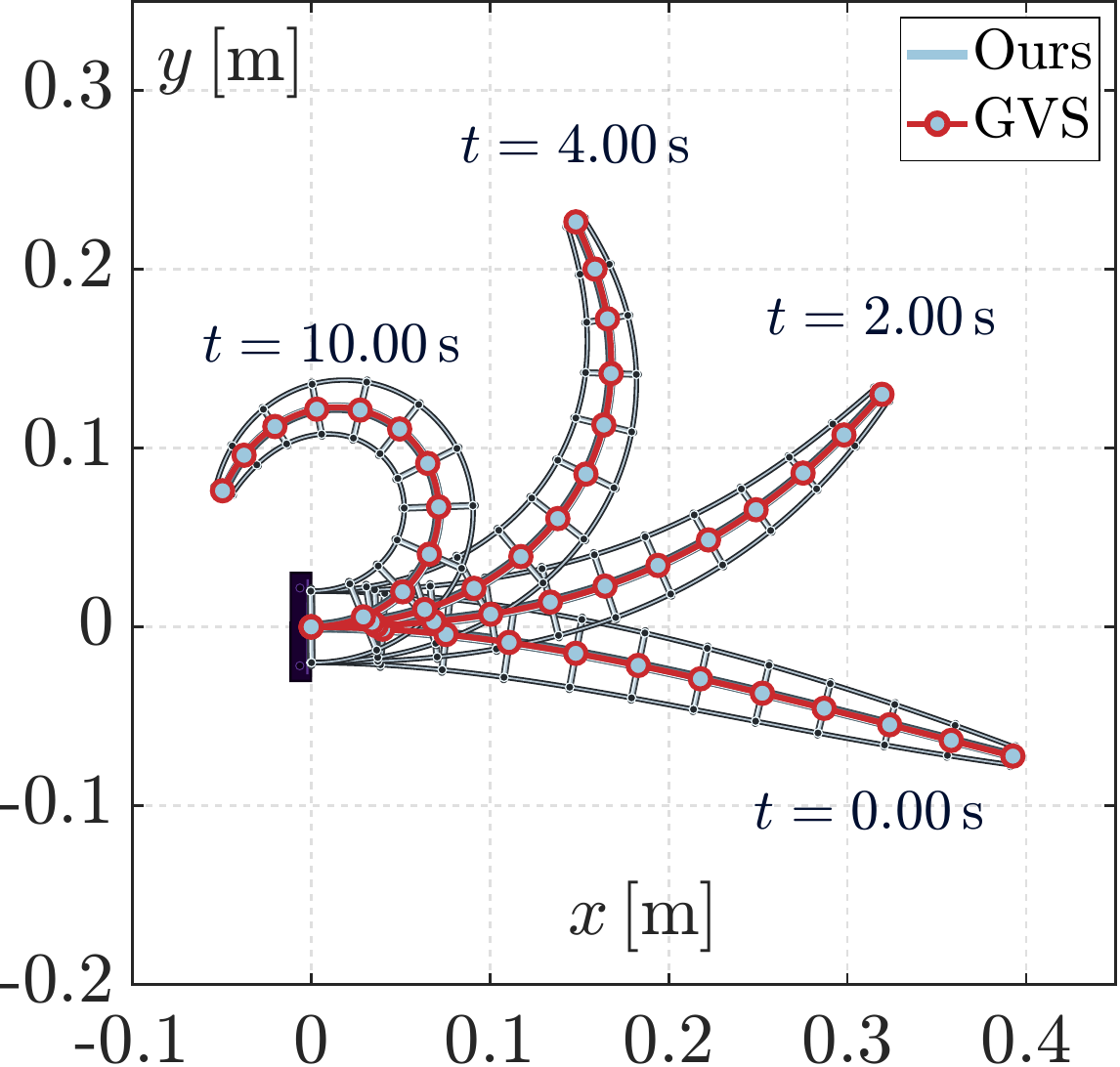}}
\hfill
\subfloat[\scriptsize Case 2
\label{fig:force-response-2}]
{\includegraphics[width=0.25\textwidth]
{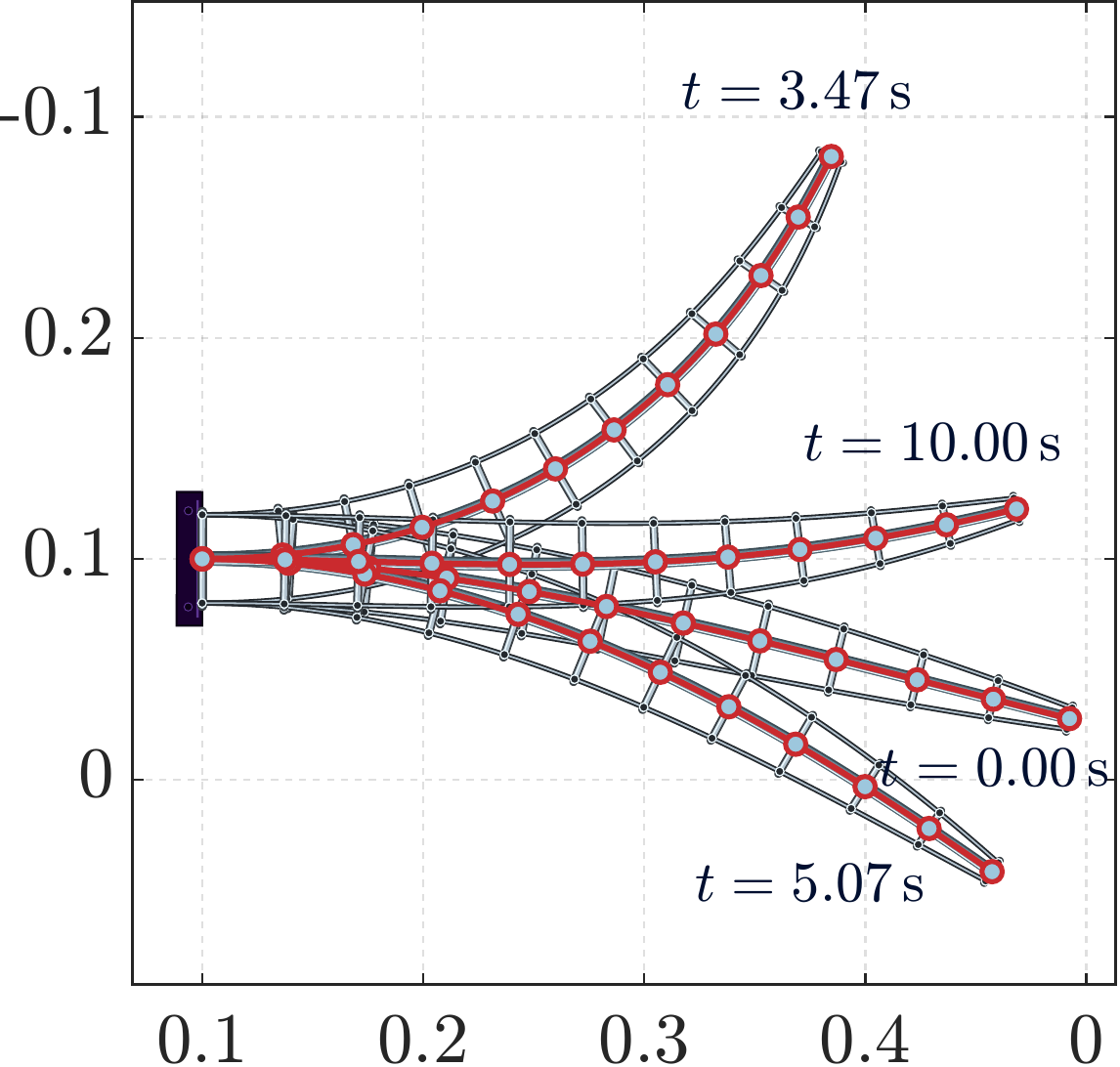}}
\hfill
\subfloat[\scriptsize Case 3
\label{fig:force-response-3}]
{\includegraphics[width=0.25\textwidth]
{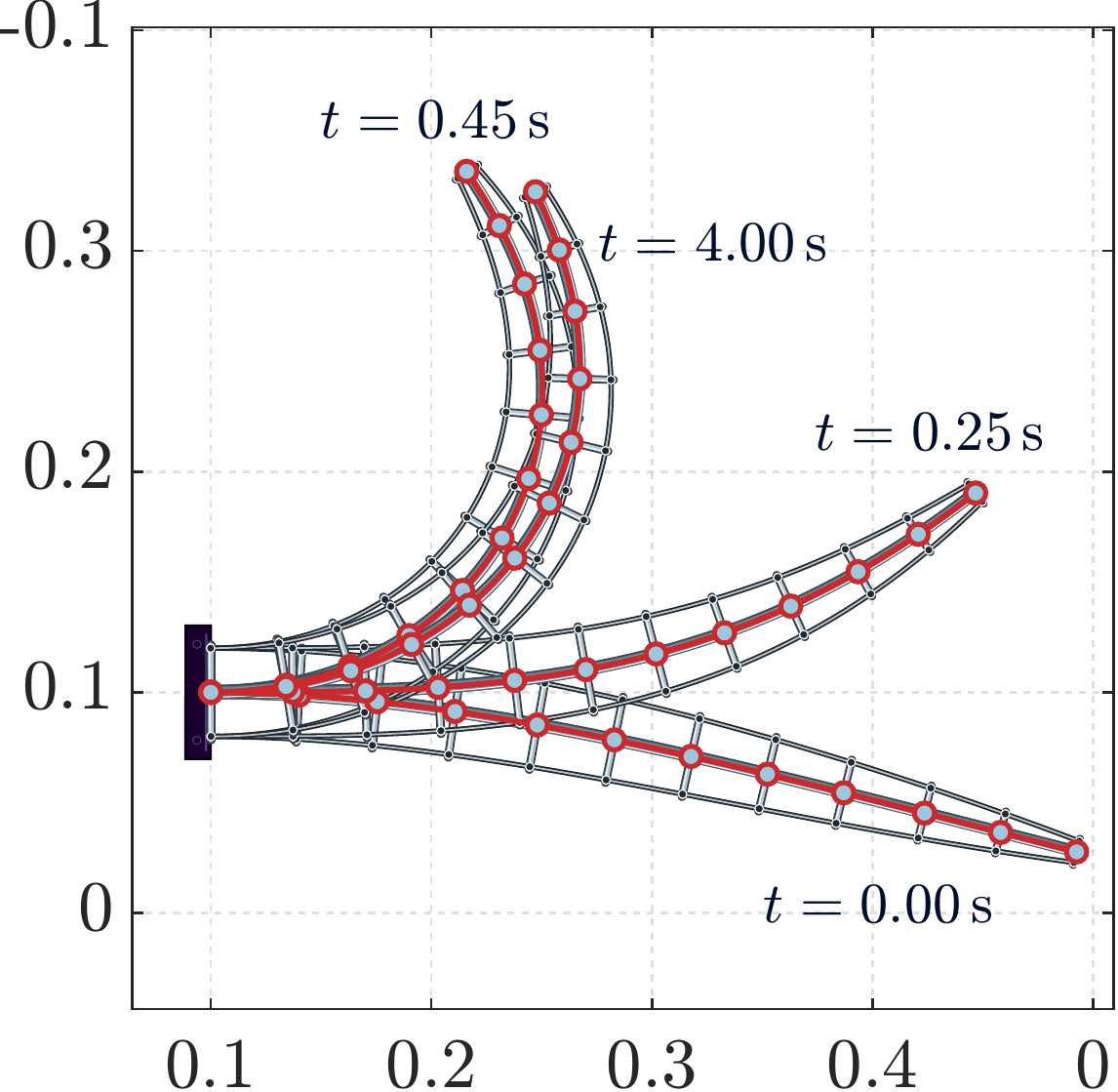}}
\hfill
\subfloat[\scriptsize Case 4
\label{fig:force-response-4}]
{\includegraphics[width=0.25\textwidth]
{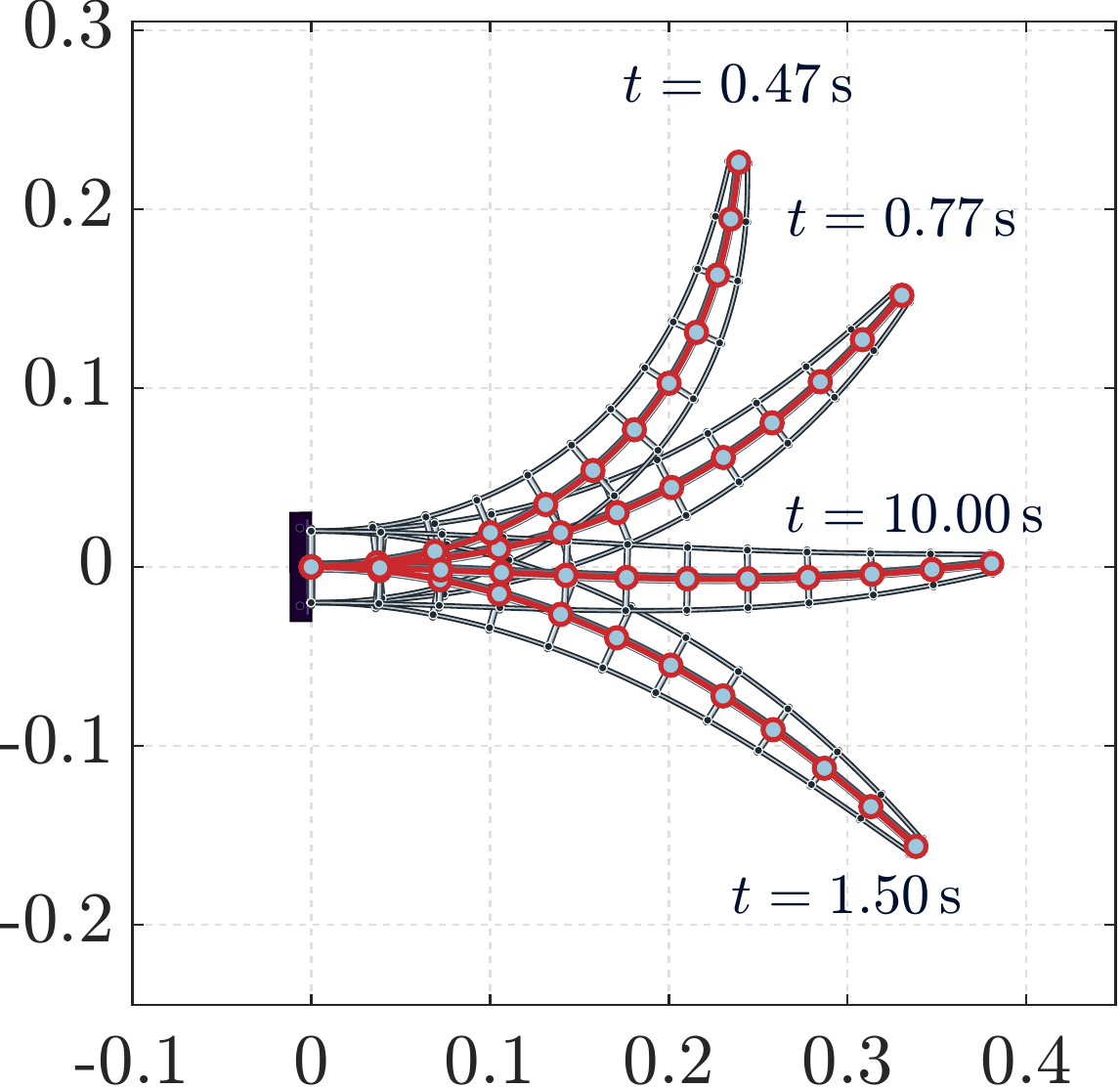}}

% \par\vspace{-1.8mm}

\subfloat[\scriptsize Case 1
\label{fig:force-residual-1}]
{\includegraphics[width=0.25\textwidth]
{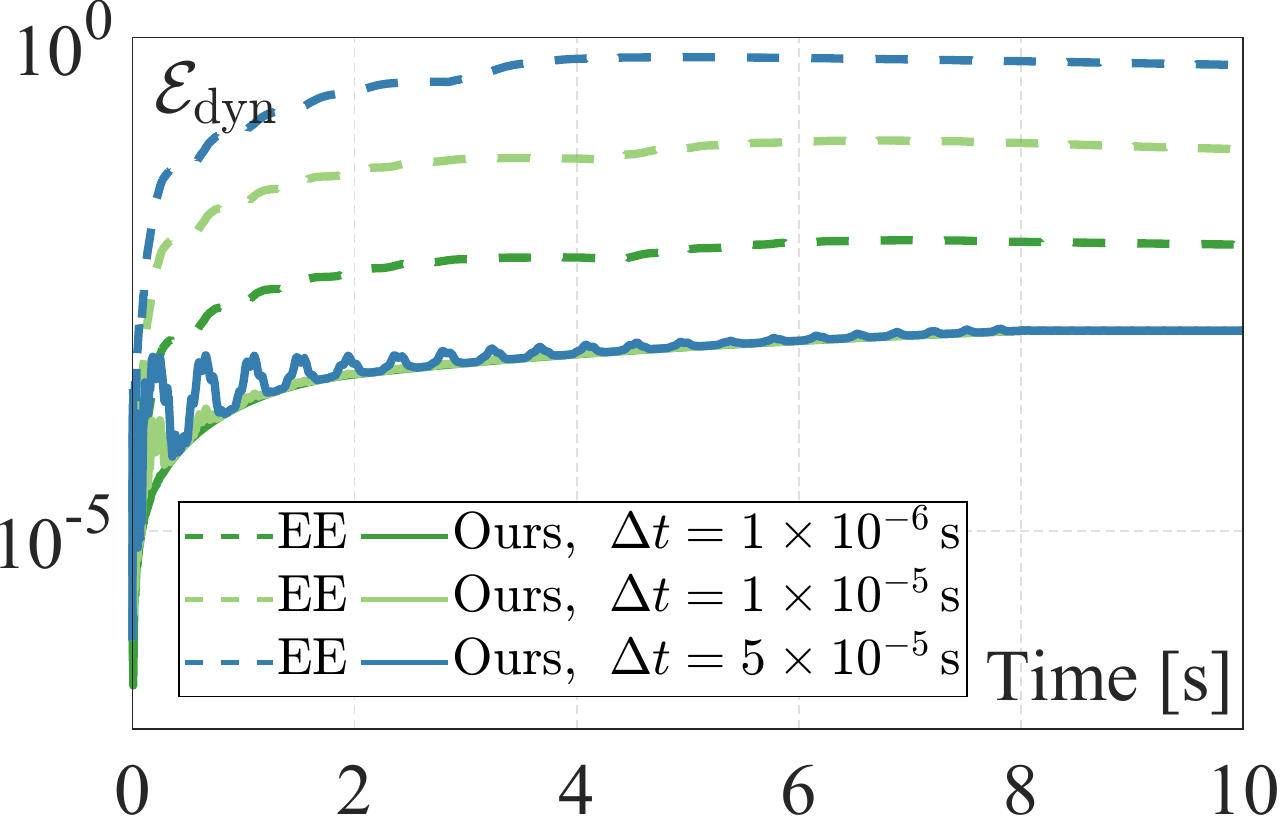}}
\hfill
\subfloat[\scriptsize Case 2
\label{fig:force-residual-2}]
{\includegraphics[width=0.25\textwidth]
{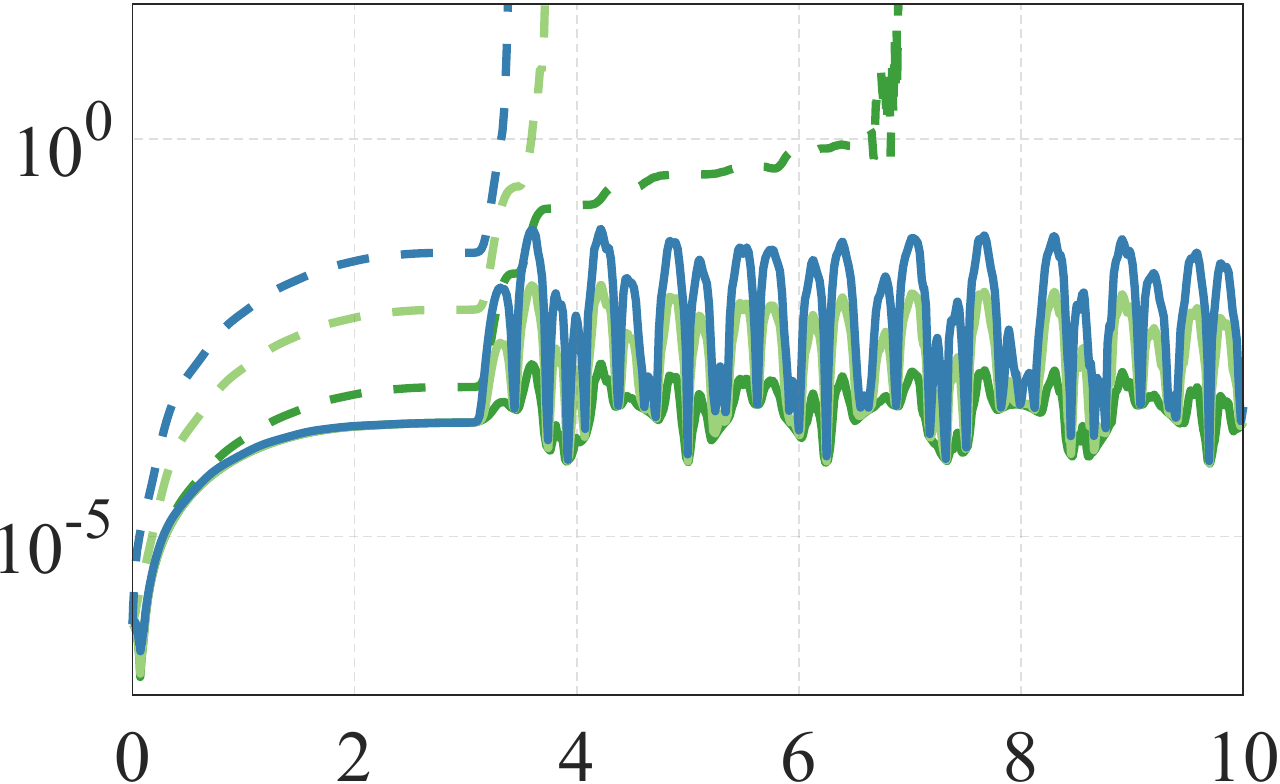}}
\hfill
\subfloat[\scriptsize Case 3
\label{fig:force-residual-3}]
{\includegraphics[width=0.25\textwidth]
{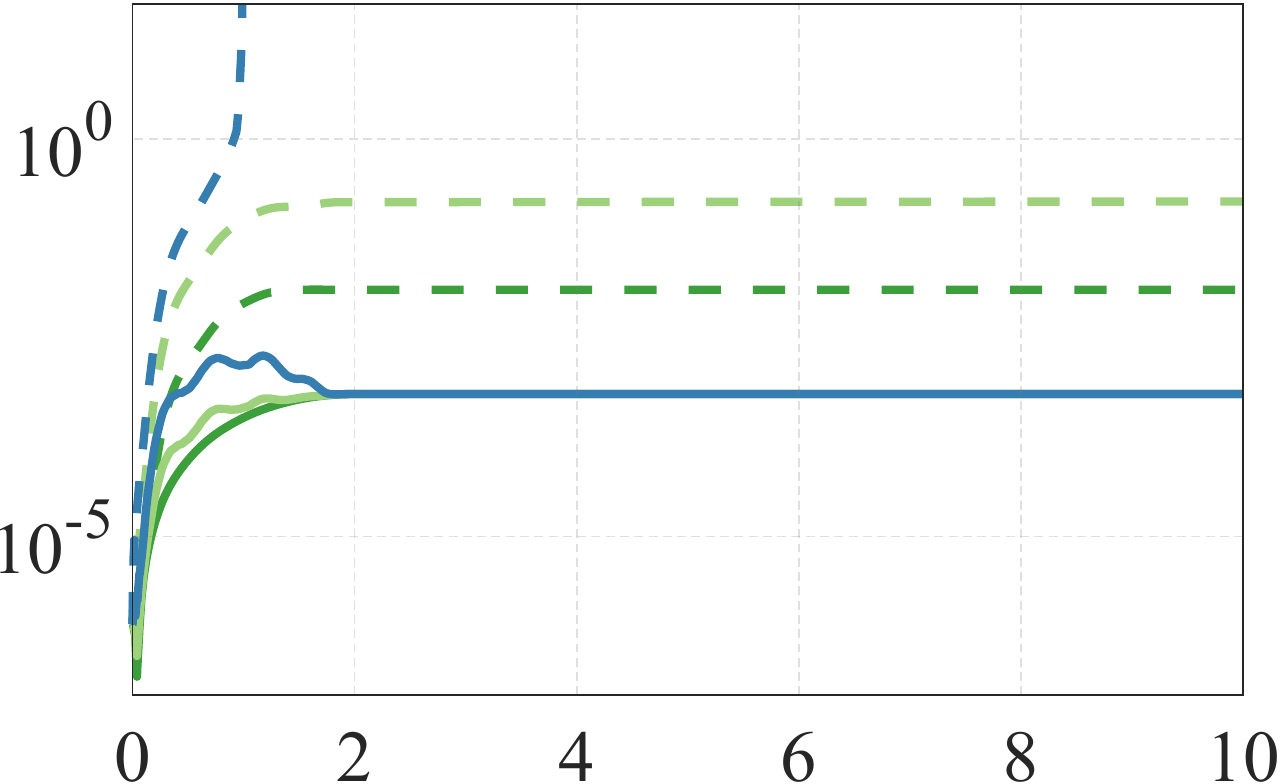}}
\hfill
\subfloat[\scriptsize Case 4
\label{fig:force-residual-4}]
{\includegraphics[width=0.25\textwidth]
{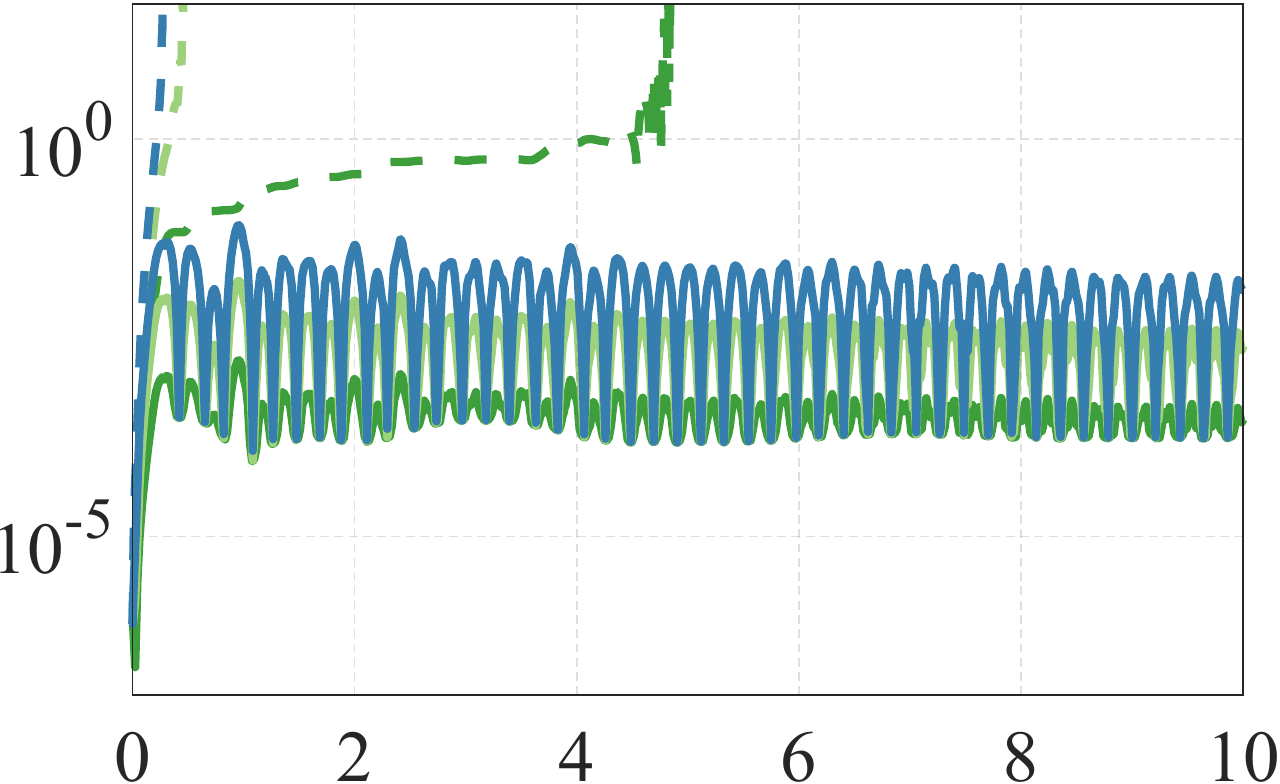}}

\caption{Force-driven numerical results under the four tendon-force
inputs.}
\label{fig:force-numerical-results}
\end{figure*}

Fig
.~\ref{fig:force-numerical-results}(a)--(d) compares the
Cartesian backbone shapes predicted by
\eqref{eq:force-driven-jerk-system} and GVS under the four
tendon-force profiles. The predictions agree along the backbone
at the reported times, including the large deflection under the
ramp input in Case~1 and the rapid change in shape following
the step input in Case~3. This agreement shows that the Cartesian formulation captures the deformation predicted by GVS in the
presence of axial deformation, nonuniform geometry, varying
tendon routing, and distributed loading. The entire shape is
available directly in Cartesian coordinates for comparison
with task references or measurements.
% Across the four cases, the proposed formulation shows
% excellent agreement with the GVS-based reference results.
% % The largest discrepancy occurs in Case~\TBD{case number} during
% % \TBD{time interval}, with a maximum Cartesian backbone-position error
% % of \TBD{value}. 
% These results verify the accuracy of the proposed
% two-field Cartesian dynamics under the combined effects of axial
% deformation, nonuniform geometry, varying tendon routing, and
% distributed loading.

\subsubsection{Effect of Residual Stabilization}

We also compare the residual-stabilized scheme in
\eqref{eq:force-driven-jerk-system} with the unstabilized
dynamics advanced by explicit Euler (EE) at
\(\Delta t\in\{1,10,50\}\,\mu\mathrm{s}\). Both methods are
evaluated using the residual of the original reduced equations,
\begin{equation*}
\small
\begin{aligned}
\mathcal E_{\mathrm{dyn}}(t)=
\left\|
\begin{bmatrix}
\mathbf r^{(P)}(t)\\
\mathbf g^{(P)}(t)
\end{bmatrix}
\right\|_\infty.
\end{aligned}
\end{equation*}
Fig.~\ref{fig:force-numerical-results}(e)--(h) shows that the
proposed scheme keeps \(\mathcal E_{\mathrm{dyn}}\) below
\(10^{-1}\) throughout the \(10\,\mathrm{s}\) simulations in all
four cases at all three time steps. At \(50\,\mu\mathrm{s}\),
stabilization reduces the final residual in Case~1 from
\(5.3\times10^{-1}\) with explicit Euler to \(1.1\times10^{-3}\),
nearly a 500-fold reduction. At the same step size, the explicit
Euler residual grows beyond the plotted range in Cases~2--4.
The scheme thus limits residual drift across the four loading
profiles while retaining explicit time stepping.

\subsubsection{Computational Evaluation}

Table~\ref{tab:computation-time} compares the mean computation
time per update for the proposed method, GVS, and EE under the
four force-input profiles at the nominal benchmark step
\(\Delta t_0=0.05\,\mathrm{ms}\). We define the relative runtime
ratio as
\begin{equation*}
\small
\begin{aligned}
\Gamma_m=
\frac{\bar t_{\mathrm{upd},m}}
     {\bar t_{\mathrm{upd,proposed}}},
\qquad m\in\{\mathrm{GVS},\mathrm{EE}\}.
\end{aligned}
\end{equation*}
where \(\bar t_{\mathrm{upd},m}\) is the mean update time
averaged across the four cases.
\begin{table}[!t]
\centering
\caption{Per-Update Computation Times \(\bar{t}_{\mathrm{upd}}\) and Relative Runtime Ratios $\boldsymbol{\Gamma_m}$}
\label{tab:computation-time}
\scriptsize
\setlength{\tabcolsep}{1.2pt}
\renewcommand{\arraystretch}{1.05}
\begin{tabular*}{\columnwidth}{@{\extracolsep{\fill}}lcccccc@{}}
\toprule
\textbf{Method}
& \textbf{Case 1}
& \textbf{Case 2}
& \textbf{Case 3}
& \textbf{Case 4}
& \textbf{Mean (ms)}
& $\boldsymbol{\Gamma_m}$ \\
\midrule
Proposed
& 0.0878 & 0.0895 & 0.1189 & 0.0972 & 0.0984 & $1.00$ \\
GVS
& 1.1086 & 1.3649 & 1.1428 & 1.2068 & 1.2058 & $12.26$ \\
EE
& 0.0819 & - & - & - & 0.0819 & $0.83$ \\
\bottomrule
\end{tabular*}
\end{table}
The proposed scheme averages \(0.0984\,\mathrm{ms}\) per update. This corresponds to a \(91.84\%\) reduction in mean
update time relative to GVS. Compared with explicit Euler, the
scheme provides the residual control shown in
Fig.~\ref{fig:force-numerical-results}(e)--(h) at an additional
mean cost of only \(8.0\,\mu\mathrm{s}\) per update (\(8.85\%\)). The scheme thus combines a per-step cost close
to EE with substantially lower residual drift and a markedly
lower update cost than GVS.

\section{Experimental Validation}
\label{sec:experimental-validation}

Last section benchmarks the Cartesian
model against GVS under prescribed tendon tensions. In
tendon-driven continuum robot prototypes, tendon displacements
are common control inputs~\cite{webster2010design}. The same
Cartesian formulation supports both actuation modes. We
therefore evaluate its full-backbone predictions under four
prescribed displacement profiles on hardware.

\subsection{Experimental Setup}
\label{subsec:experimental-setup}

% The experimental platform is shown in
% Fig.~\ref{fig:experimental-setup}. The robot is actuated by
% two motor-driven tendons arranged antagonistically. Its physical and geometric
% parameters are summarized
% in Table~\ref{tab:experimental-parameters}. The backbone motion is measured using
% \TBD{vision or motion-capture system}, with
% \TBD{number and type of markers or extracted centerline points}
% distributed along the backbone at a sampling rate of 7. The experimental backbone has sufficiently high axial stiffness that
% axial deformation is negligible over the tested range, with
% \(\lambda(s,t)\approx1\). Accordingly, the tendon displacements are
% commanded antagonistically as
% $
% \overline{\Delta l}(t)
% =
% \overline{\Delta l_1}(t)
% =
% -\overline{\Delta l_2}(t).
% $
% The four prescribed tendon-displacement profiles are summarized in
% Table~\ref{tab:experimental-parameters}. They cover slow deformation,
% rapid transients, sustained oscillation, and amplitude-varying
% oscillatory motion.

\begin{figure}[t]
\centering
\includegraphics[width=1\columnwidth]{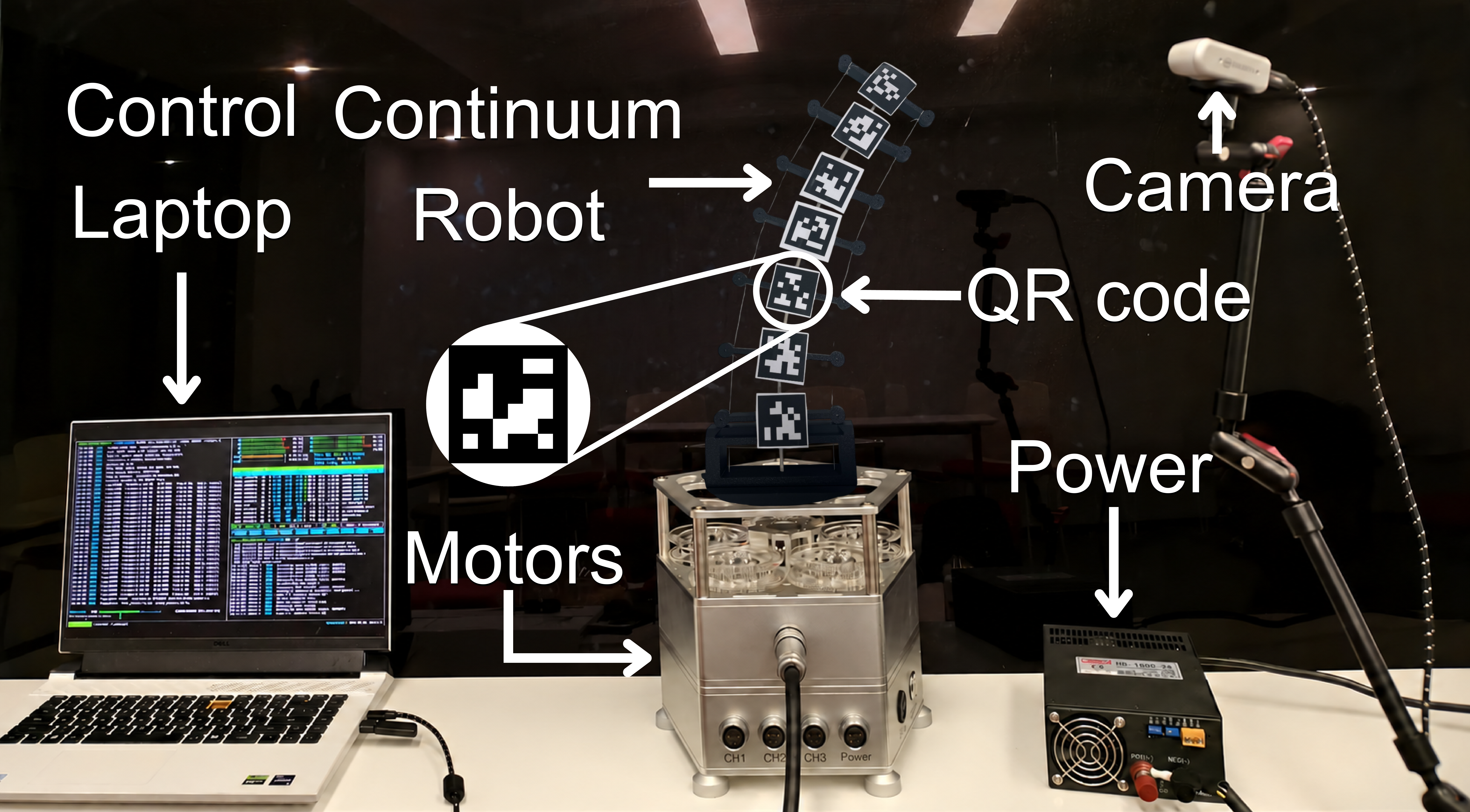}
\caption{Experimental platform.}
\label{fig:experimental-setup}
\end{figure}

The experimental platform is shown in
Fig.~\ref{fig:experimental-setup}. Two DC motors drive the
antagonistically routed tendons, and a high-speed camera tracks
planar 7 AprilTag markers along the backbone at
\(60\,\mathrm{Hz}\). The backbone is axially stiff,
so axial deformation is negligible over the test range
(\(\lambda(s,t)\approx1\)). Neglecting axial deformation in
\eqref{eq:dynamic-tendon-displacements} gives the equal and opposite
tendon-displacement relation used in the trials,
\(\overline{\Delta l}(t)=\overline{\Delta l}_1(t)
=-\overline{\Delta l}_2(t)\).
Table~\ref{tab:experimental-parameters} lists the robot parameters
and the four input profiles.

\begin{table}[!t]
\centering
\caption{Experimental Parameters and Tendon-Displacement Input Profiles}
\label{tab:experimental-parameters}
\footnotesize
\setlength{\tabcolsep}{2pt}
\renewcommand{\arraystretch}{1.08}

\begin{tabular*}{\columnwidth}{
@{\extracolsep{\fill}}
p{0.35\columnwidth}
p{0.14\columnwidth}
p{0.31\columnwidth}
p{0.10\columnwidth}
@{}}
\toprule
\textbf{Parameter}
& \textbf{Symbol}
& \textbf{Value}
& \textbf{Unit} \\
\midrule

Backbone length
& \(L\)
& 0.40
& m \\

Cross-sectional diameter
& \(D\)
& 0.004
& m \\

Young's modulus
& \(E\)
& $2\times10^9$
& Pa \\

Mass density
& \(\rho\)
& 11970
& \(\mathrm{kg/m^3}\) \\

Cross-sectional area
& \(A\)
& $1.26\times10^{-5}$
& \(\mathrm{m^2}\) \\

Second moment of area
& \(I\)
& $1.26\times10^{-11}$
& \(\mathrm{m^4}\) \\

Tendon-routing distance
& \(W\)
& 0.11
& m \\

\bottomrule
\end{tabular*}

\vspace{0.8em}

\centering
\footnotesize
\setlength{\tabcolsep}{1.5pt}
\setlength{\heavyrulewidth}{0.6pt}
\setlength{\lightrulewidth}{0.35pt}
\renewcommand{\arraystretch}{1.15}

\begin{tabular*}{\columnwidth}{
    @{\extracolsep{\fill}}cll@{}
}
\toprule
\textbf{Case}
& \textbf{Input profile}
& \multicolumn{1}{c@{}}{
    $\boldsymbol{\overline{\Delta l}(t)}$
} \\
\midrule

A & Slow ramp
& $0.008t,0\leq t\leq 9\,\mathrm{s}$ \\
\addlinespace[3pt]

B & Rapid transition
& $0.14U(t),0\leq t\leq 9\,\mathrm{s}$ \\
\addlinespace[3pt]

C & \makecell[l]{Ramp and\\sinusoidal excitation}
& $\begin{cases}
0.04t,& 0\leq t<2\mathrm{s},\\
0.08+0.018\sin[2\pi(t-2)], & 2\leq t<6\mathrm{s},\\
0.24-\frac{0.08t}{3},& 6\leq t\leq9\mathrm{s}.
\end{cases}$ \\
\addlinespace[3pt]

D & \makecell[l]{Decaying\\sinusoidal excitation}
& $\begin{cases}
    0.046-0.12\,e^{-0.35t}\,\sin(2\pi t),\!\!\!\!& 0\leq t<4\mathrm{s},\\
    0.046,& 4\leq t\leq 9\mathrm{s}.
\end{cases}$ \\

\bottomrule
\end{tabular*}
\end{table}
\subsection{Experimental Results and Analysis}
\begin{figure*}[h]
\centering
{\includegraphics[width=0.245\textwidth]
{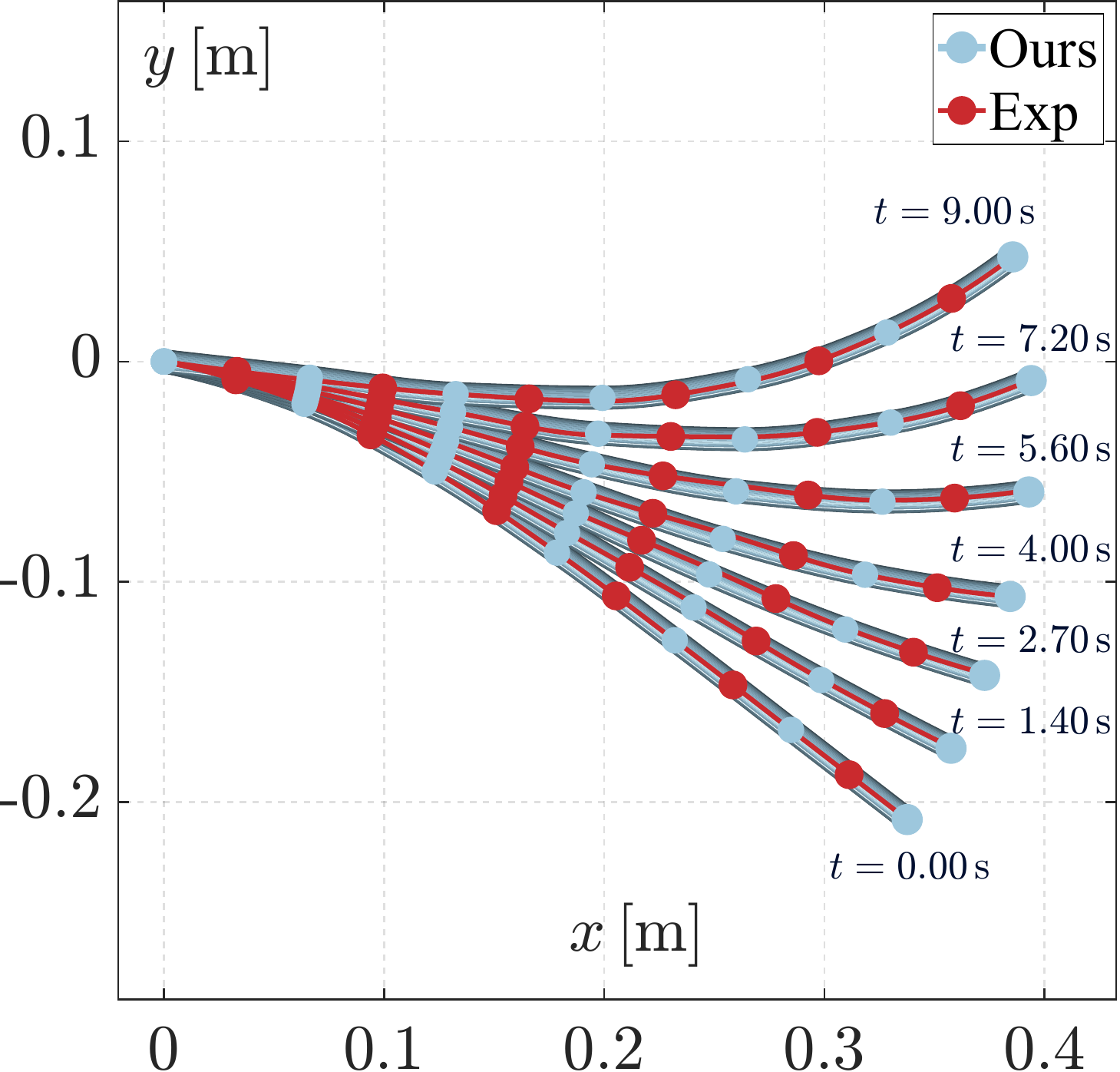}}
\hfill
{\includegraphics[width=0.245\textwidth]
{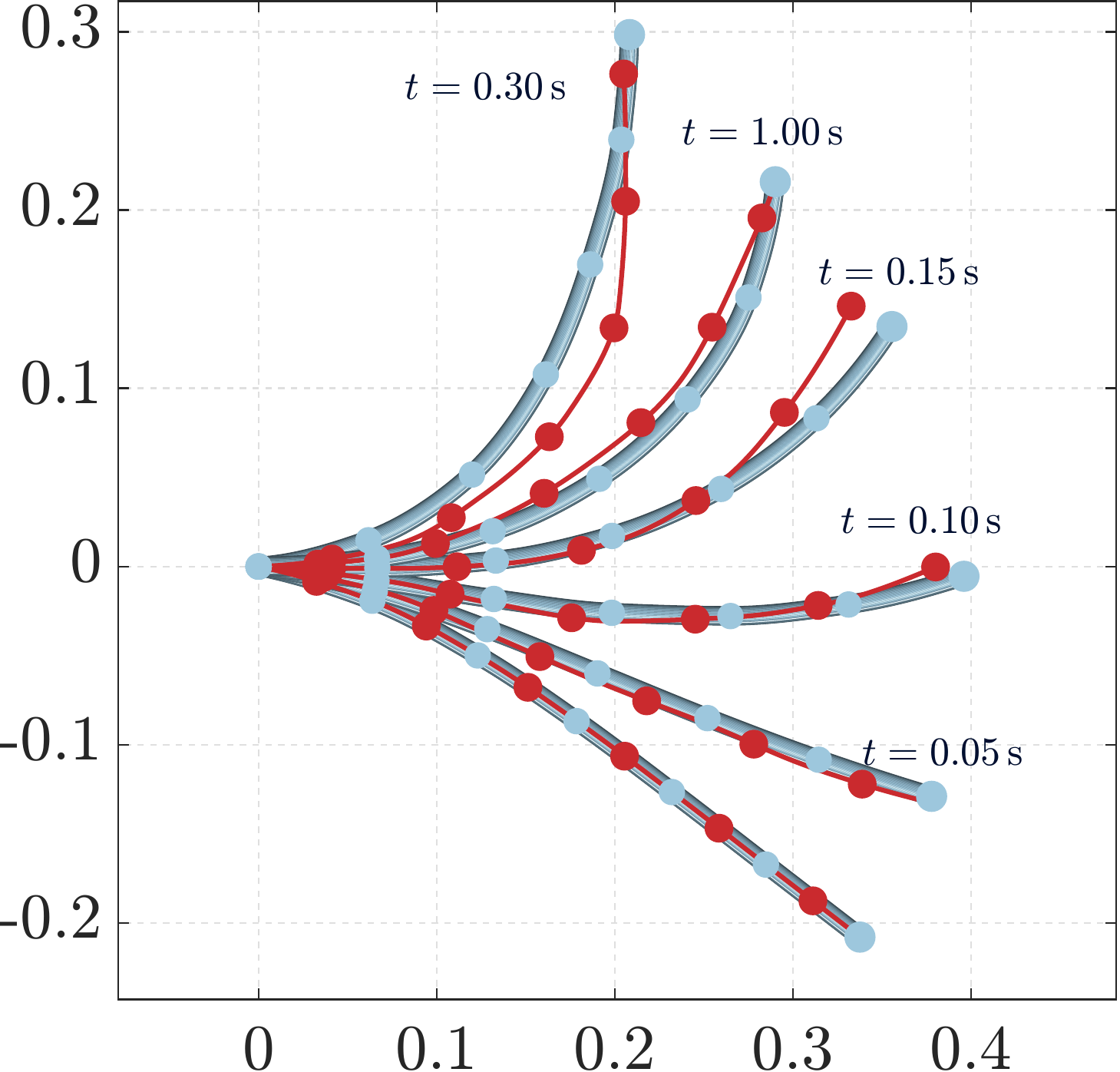}}
\hfill
{\includegraphics[width=0.245\textwidth]
{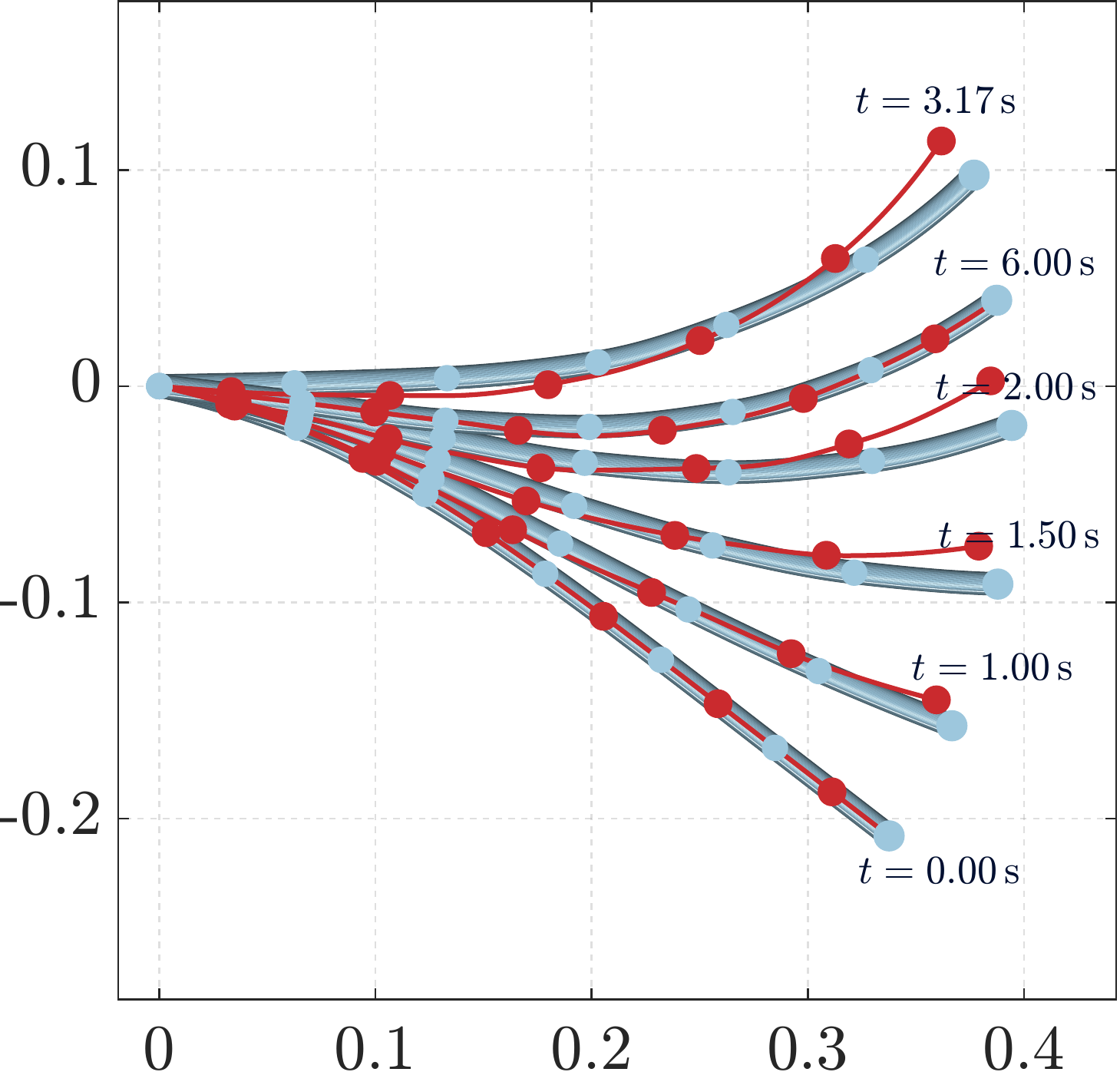}}
\hfill
{\includegraphics[width=0.245\textwidth]
{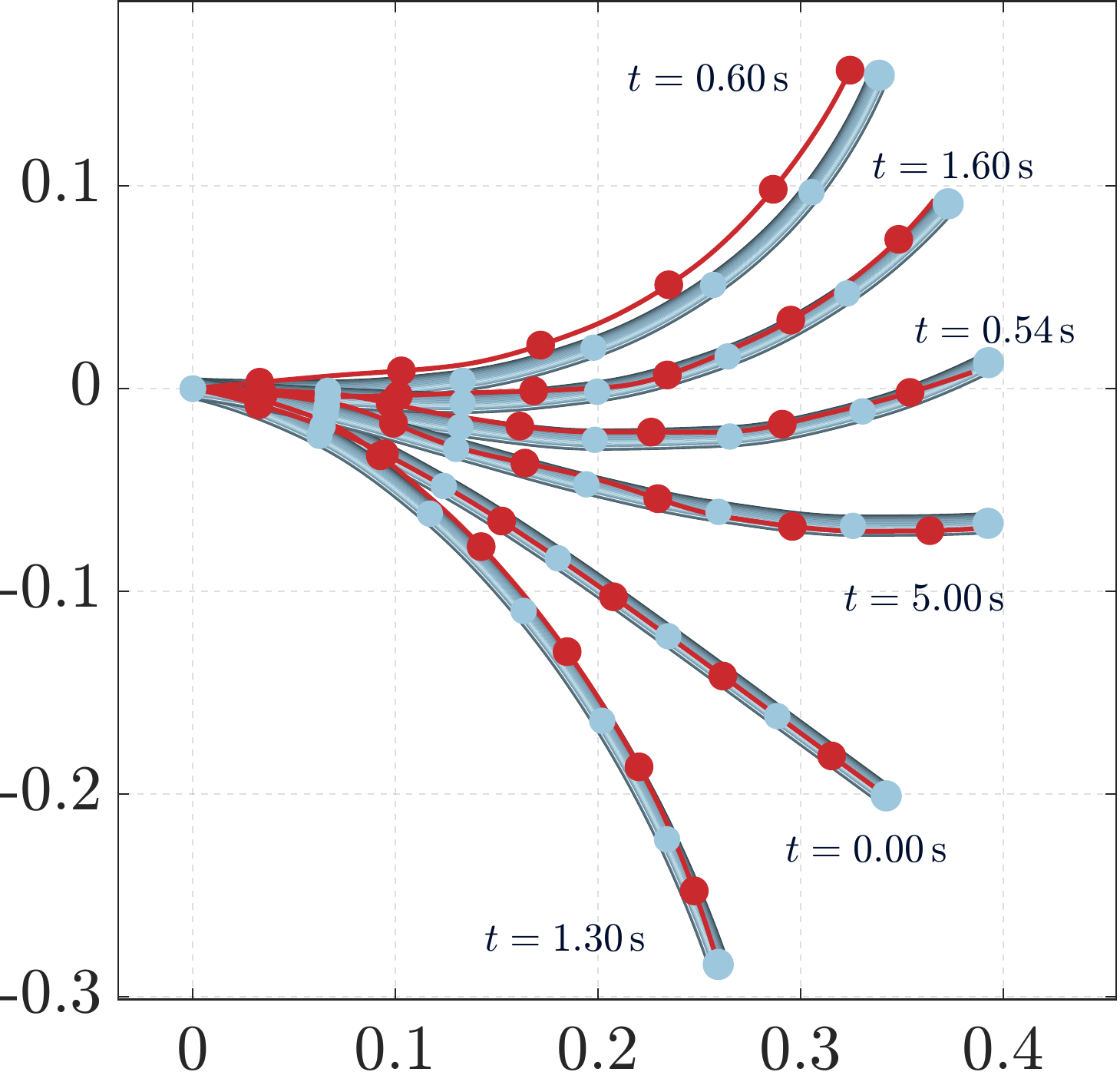}}
{\includegraphics[width=0.245\textwidth]
{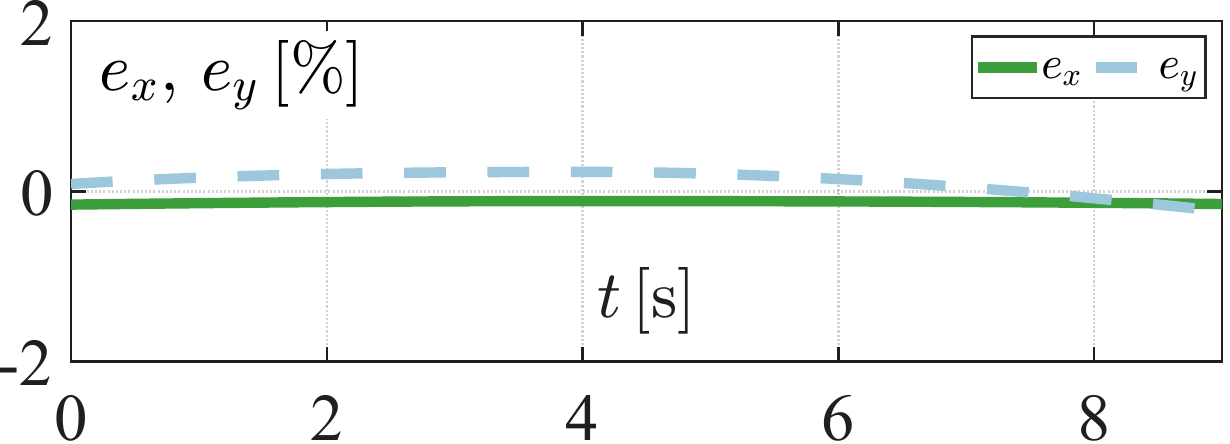}}
\hfill
{\includegraphics[width=0.245\textwidth]
{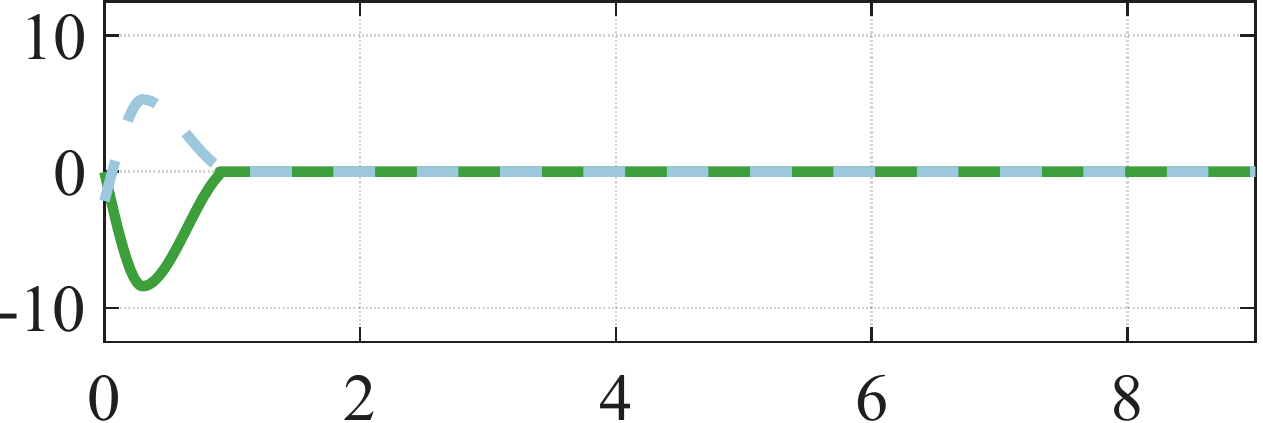}}
\hfill
{\includegraphics[width=0.245\textwidth]
{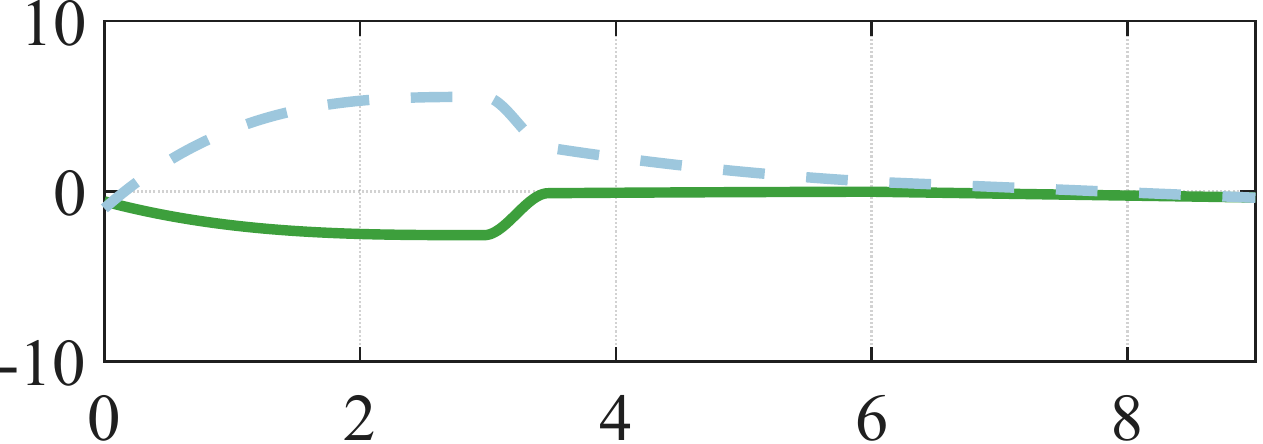}}
\hfill
{\includegraphics[width=0.245\textwidth]
{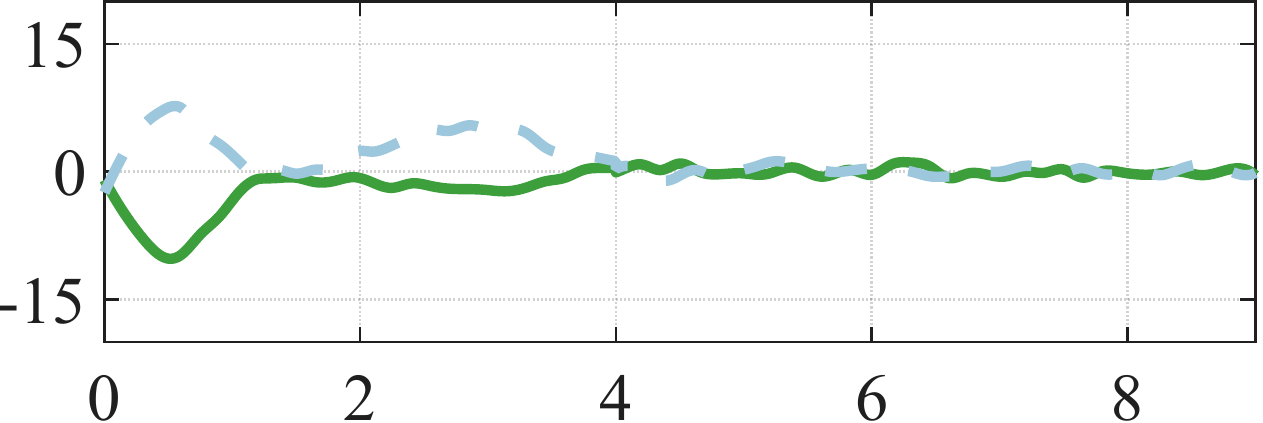}}
% \par\vspace{-1.8mm}

\subfloat[\scriptsize Case A
\label{fig:exp-a-tip}]
{\includegraphics[width=0.245\textwidth]
{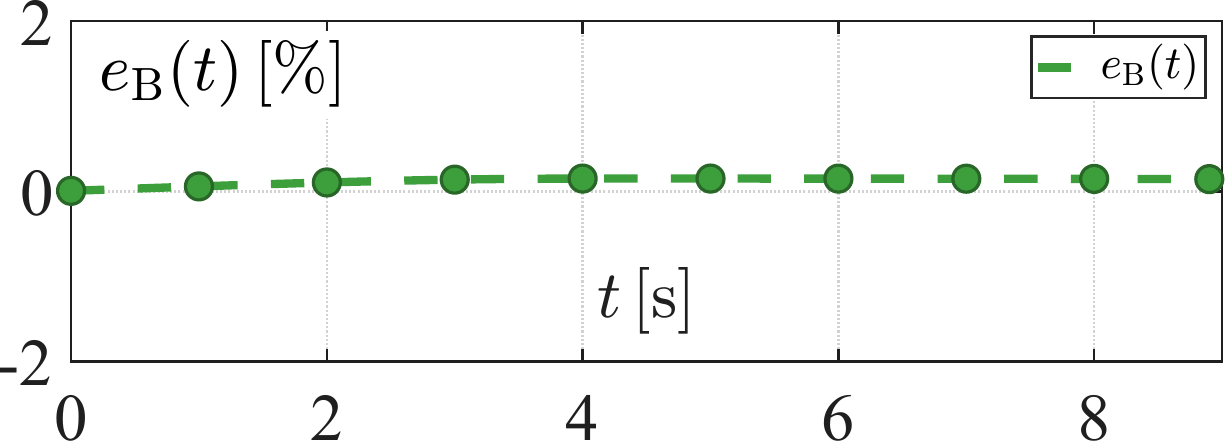}}
\hfill
\subfloat[\scriptsize Case B
\label{fig:exp-b-tip}]
{\includegraphics[width=0.245\textwidth]
{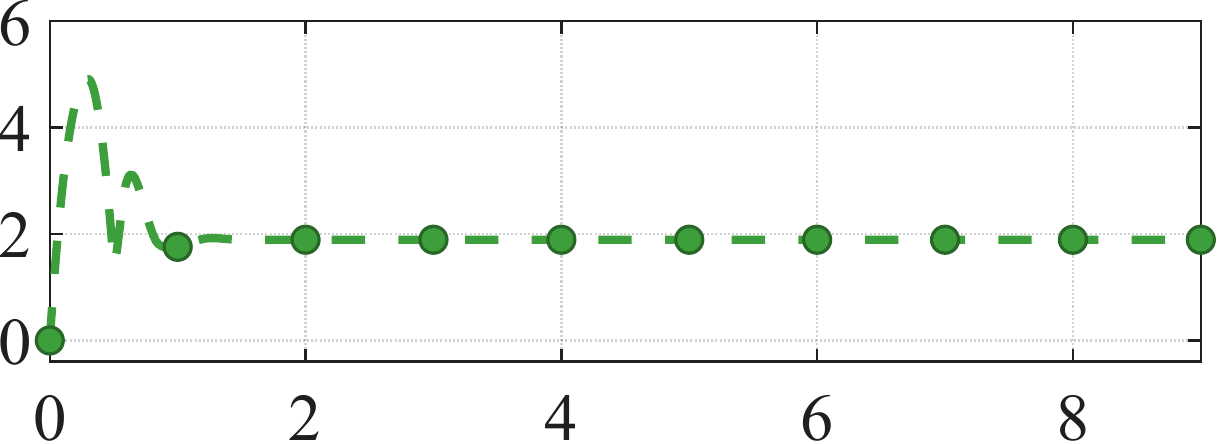}}
\hfill
\subfloat[\scriptsize Case C
\label{fig:exp-c-tip}]
{\includegraphics[width=0.245\textwidth]
{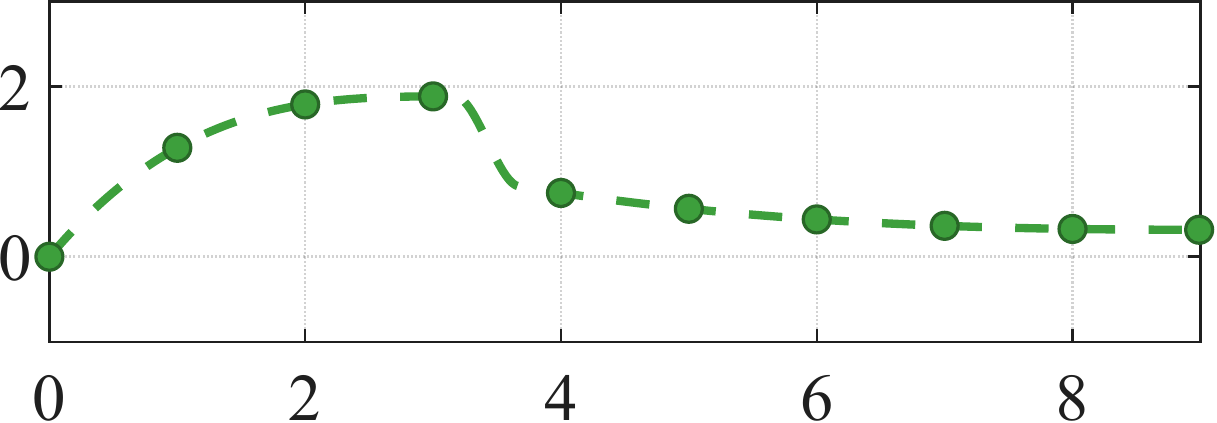}}
\hfill
\subfloat[\scriptsize Case D
\label{fig:exp-d-tip}]
{\includegraphics[width=0.245\textwidth]
{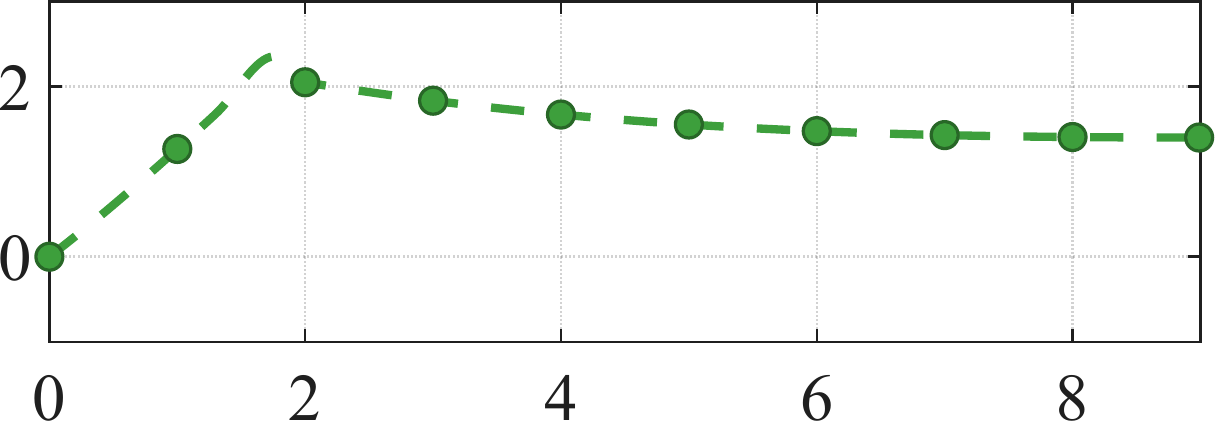}}
\caption{Experimental validation under the four tendon-displacement
inputs. }
\label{fig:experimental-results}
\end{figure*}

Fig.~\ref{fig:experimental-results} compares the predicted and
measured backbone shapes at selected times (top row). The middle
row shows the signed tip-position errors \(e_x(t)\) and \(e_y(t)\),
and the bottom row shows the mean backbone-position error \(e_B(t)\).
Let \(x_{\mathrm{exp}}(s,t)\) and \(y_{\mathrm{exp}}(s,t)\) denote
the measured coordinates corresponding to the predicted coordinates
\(x(s,t)\) and \(y(s,t)\) at the same reference arc length \(s\)
and time \(t\). The tip errors are evaluated at \(s=L\), and all
three errors are expressed as percentages of the reference backbone
length \(L\):
\begin{equation*}
\small
\begin{aligned}
e_x(t)
&= \frac{x_{\mathrm{exp}}(L,t)-x(L,t)}{L}\times 100\%,\\
e_y(t)
&= \frac{y_{\mathrm{exp}}(L,t)-y(L,t)}{L}\times 100\%,\\
e_B(t)
&= \frac{1}{L^2}\int_0^L
\left\|
\begin{bmatrix}
x_{\mathrm{exp}}(s,t)-x(s,t)\\
y_{\mathrm{exp}}(s,t)-y(s,t)
\end{bmatrix}
\right\|_2\,\mathrm{d}s \times 100\%.
\end{aligned}
\end{equation*}
Fig.~\ref{fig:experimental-results} shows that the predicted
shapes follow the measured deformation along the full backbone.
The mean backbone-position error \(e_B\) stays below \(0.2\%\)
during the slow ramp in Case~A and below \(2.4\%\) throughout
the oscillatory trials in Cases~C and~D. The error approaches
\(5\%\) only during the rapid step response in Case~B, peaking
at approximately \(4.9\%\) at \(t=0.30\,\mathrm{s}\) before
settling near \(1.9\%\). The model thus captures the Cartesian dynamics
of the full backbone directly from tendon-displacement commands,
including during rapid and oscillatory motion.

\section{Conclusion}

We propose a Cartesian dynamic model for planar tendon-driven
continuum robots that directly predicts the full backbone shape
under prescribed tendon tensions or independently prescribed
tendon displacements. In simulation, the predicted backbone
shapes agree with GVS at the reported times. The proposed scheme
controls residual drift across the tested step sizes at an
average additional cost of \(8.0\,\mu\mathrm{s}\) per update
relative to explicit Euler. Updates average \(0.0984\,\mathrm{ms}\),
about one-twelfth the GVS update time. In four hardware trials,
the normalized mean backbone-position error peaks at \(4.9\%\)
during the rapid step response and stays below \(2.4\%\) in the
other three trials. These results support direct Cartesian shape
prediction for task-space estimation and control. Future work
will extend the formulation to spatial continuum robots and
evaluate it in closed-loop shape estimation and task-space
feedback control.

\bibliographystyle{IEEEtran}
\bibliography{reference}

\end{document}